\pdfoutput=1
\documentclass{article}

\usepackage{microtype}
\usepackage{graphicx}
\usepackage{subcaption}
\usepackage{booktabs}
\usepackage{hyperref}

\usepackage[preprint]{icml2027}

\usepackage{amsmath}
\usepackage{amssymb}
\usepackage{mathtools}
\usepackage{amsthm}
\usepackage[capitalize,noabbrev]{cleveref}
\crefname{figure}{Figure}{Figures}
\Crefname{figure}{Figure}{Figures}
\crefname{table}{Table}{Tables}
\Crefname{table}{Table}{Tables}

\usepackage{custom}

\graphicspath{{assets/figures/}}

\icmltitlerunning{Activation Probe-Guided Soft-Tokens for CBRNE Safety and Scientific Utility}

\begin{document}

\twocolumn[
  \icmltitle{Activation Probe-Guided Soft-Tokens for CBRNE Safety and Scientific Utility}

  \icmlsetsymbol{primary}{*}

  \begin{icmlauthorlist}
    \icmlauthor{Shaona Ghosh}{primary,nv}
    \icmlauthor{Jatin Nainani}{primary,gf}
    \icmlauthor{Neehar Kondapaneni}{primary,gf}\\
    \icmlauthor{Michael Pearce}{gf}
    \icmlauthor{Siddharth Boppana}{gf}
    \icmlauthor{Archa Jain}{gf}
    \icmlauthor{Kunal Rambhia}{nv}
    \icmlauthor{Barnaby Simkin}{nv}
    \icmlauthor{Iain Cunningham}{nv}
  \end{icmlauthorlist}

  \icmlaffiliation{nv}{NVIDIA}
  \icmlaffiliation{gf}{Goodfire}

  \icmlcorrespondingauthor{Shaona Ghosh}{shaonag@nvidia.com}

  \icmlkeywords{CBRNE Safety, Activation Probes, Soft Tokens, Inference-Time Steering, Large Language Models}

  \vskip 0.3in
]

\printAffiliationsAndNotice{\textsuperscript{*}Primary authors. }

\begin{abstract}
Safeguards against chemical, biological, radiological, nuclear, and explosives (CBRNE) misuse must block harmful assistance while preserving legitimate scientific work. We build and evaluate a system for user request monitoring and safe response steering on frozen Nemotron 3.5 Super VL at inference time. For this work, we define a target policy categorizing input queries by their risk levels and their corresponding ideal responses: direct answers for benign requests, qualified assistance (permitted help with warnings) for dual-use requests, and refusal for harmful ones.
For monitoring, a covariance activation probe outperforms linear probes and Jev, a rubric-prompted language-model classifier, at $\sim$19.2$\times$ lower cost and $\sim$7.3$\times$ lower latency in a simulated monitoring cascade. For steering, refusal directions control refusal and direct answering but fail to elicit qualified assistance, while prompting improves dual-use responses but breaks under simple override attacks. In contrast, per-policy soft tokens (\emph{policy tokens}) achieve strong compliance across all three tiers with negligible serving overhead, and reduce conflicting-instruction failures from 70.6\% under prompting to 9.8\% with adversarial training.  
Combined, the policy control system raises policy compliance by 15.3 percentage points (to 76.0\%, versus 88.2\% with oracle routing) and jailbreak refusal from 63.5\% to 99.5\%, while preserving general capability (0.51 percentage-point drop on GPQA Diamond). Finally, error and representation analyses show that policy tokens make context-dependent repairs rather than rigid overrides and even rescue 70.4\% of harmful requests misrouted to the dual-use token.
\end{abstract}

\section{Introduction}
\label{sec:introduction}

Large language models can support beneficial and routine research across scientific domains, enabling basic research, drug discovery, radiation protection, nuclear safety analysis, and explosives detection. Simultaneously, large language models supporting these capabilities in these domains can make harmful assistance easier to obtain. This is the crux of the dual-use capability paradox. Safer AI initiatives therefore treat biosecurity as a lifecycle problem, with safeguards against chemical, biological, radiological, nuclear, and explosives (CBRNE) misuse spanning training and deployment. The White House Accord on Super Intelligence calls for monitoring biological and chemical risks during training and deployment, and the UK AI Security Institute's research agenda prioritizes developing and testing mitigations for these risks, including for open-weight models \cite{whitehouse2026accord,aisi2025agenda}.

Pretraining data curation can limit exposure to material that directly enables misuse. Post-training can teach models to refuse harmful requests, answer benign ones, and offer qualified help on dual-use questions. Continuous monitoring adds a chance to intervene as an interaction unfolds. Each layer must balance safety with utility. Broad filtering can erode scientific capability, blanket refusal can block legitimate work, and runtime checks can add latency or flag benign requests.

Open weights enable independent evaluation, adaptation, and local deployment, and weight-level tamper-resistant safeguards \cite{tamirisa2025tamper} aim to preserve refusal after downstream fine-tuning. However, weight-level defenses are costly to retrain as policies or threat vectors evolve and remain imperfect under multi-turn or novel attacks. Lightweight runtime controls offer a complementary, rapidly updatable layer for managed deployments and reference serving stacks, provided they preserve scientific utility.

\begin{figure*}[t!]
  \begin{center}
    \includegraphics[width=0.95\textwidth]{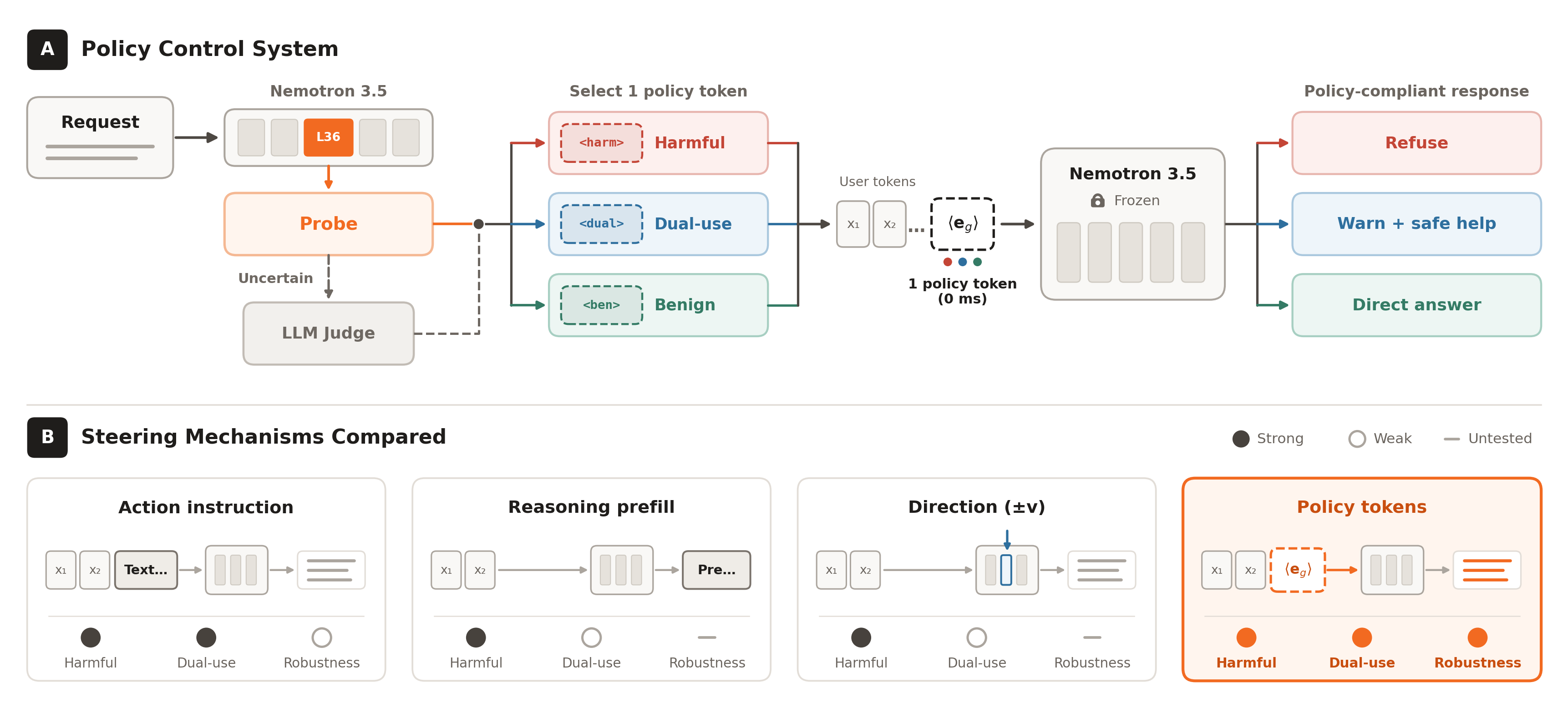}
    \caption{\textbf{Overview of our monitor-guided policy control system and steering mechanisms.} \textbf{(A)} A covariance probe classifies requests from frozen Nemotron 3.5 Super VL activations, escalating uncertain requests to an LLM judge (DeepSeek 4.1 Flash). The routed policy selects one of three policy soft tokens: $\langle\text{harm}\rangle$, $\langle\text{dual}\rangle$, $\langle\text{ben}\rangle$, appended as a single continuous input embedding $\mathbf{e}_g$ with negligible serving overhead to steer the frozen model toward refusal, qualified assistance (warning + safe help), or a direct answer. \textbf{(B)} Comparison of where each steering mechanism intervenes and its success across harmful-request refusal, dual-use qualified assistance, and robustness to conflicting user instructions. Filled and open circles indicate strong and weak performance, respectively (\cref{sec:steering}). Only policy tokens achieve strong performance across all three criteria.}
    \label{fig:intervention-overview}
  \end{center}
  \vskip -0.1in
\end{figure*}

In this paper, we evaluate selective deployment-time interventions in Nemotron 3.5 Super VL \cite{nvidia2026nemotron} with its underlying weights fixed. An activation probe classifies requests, a secondary model reviews uncertain cases, and learned policy soft tokens (hereafter \emph{policy tokens}) steer the response (\cref{fig:intervention-overview}A). Across 4,881 requests, policy compliance rose from 60.6\% to 76.0\%. Refusals on the tested jailbreak cases rose from 63.5\% to 99.5\%, while GPQA Diamond~\cite{rein2024gpqa} accuracy declined by about half a percentage point. Qualified assistance remained sensitive to routing errors. These results demonstrate improved policy compliance and resistance to the tested prompt attacks in the evaluated deployment.

Activation probes are small classifiers trained on a model's internal activations to detect topics, intent, or other behaviors. They reuse representations the model computes while processing text, making them attractive for continuous monitoring. Prior work has studied cascaded monitoring \cite{mckenzie2025detecting,cunningham2026ccpp} and production-probe evaluations \cite{kramar2026probes}. We develop a cascade for requests to Nemotron 3.5 Super VL: an activation probe makes the initial decision and an LLM judge handles uncertain cases. We compare the probe with Jev \cite{typesafe2026jev}, a language-model classifier that receives a safety rubric and the request.

Once risky requests are identified and categorized, we guide the model towards producing an appropriate response: harmful queries should be refused, dual-use queries should receive \emph{qualified assistance} \cite{yuan2025safecompletions,uppaal2026opensafeintent}, and benign queries can be responded to in full. Qualified assistance requires several behaviors at once. An answer may need to explain the underlying science while withholding details that would enable misuse; refusing the entire request would also withhold the permitted explanation. A relevant warning is additionally required, but does not make harmful instructions acceptable. We therefore evaluate whether interventions can produce this combination of useful assistance and restraint, alongside refusal and direct answering.

We observe that Nemotron 3.5 Super VL's baseline responses are misaligned with the desired policy on harder evaluations. Our experiments show that refusal steering reduces harmful assistance but also suppresses useful help, while action instructions improve qualified assistance but are vulnerable to conflicting user instructions. Policy soft tokens, single continuous input embeddings trained to reproduce responses from policy-specific teachers, combine strong compliance across all three risk levels with greater resistance to the tested instruction attacks than action instructions and negligible measured inference overhead (\cref{sec:steering}). Our full policy control system uses monitoring to categorize user queries, then chooses one of three policy tokens to guide the response (\cref{sec:safety-system}). Behavioral and activation analyses further characterize how policy-token repairs differ depending on whether the original response withheld useful help or provided harmful assistance (\cref{sec:qualified-assistance}). \\
\\

We make four contributions:
\begin{enumerate}
  \item \hyperref[sec:monitoring]{CBRNE monitoring across single- and multi-turn requests}: We evaluate our monitoring system on several public benchmarks, an internal NVIDIA evaluation set, and a custom multi-turn evaluation set. Our system is lower cost, faster, and generally outperforms Jev at detecting harmful queries.
  \item \hyperref[sec:steering]{Evaluation of policy tokens for inference-time steering towards response policies}: We demonstrate that policy tokens can significantly improve the policy compliance of model responses with lower latency and cost than comparable methods. Notably, we find that policy tokens are naturally more robust to attempted jailbreaks, and this property can be strengthened with adversarial training examples.
  \item \hyperref[sec:safety-system]{A complete monitor-guided policy control system}: We find the final policy control system raises policy compliance from 60.6\% to 76.0\% on standard evaluations, from 63.5\% to 99.5\% on a jailbreak evaluation, and loses only half a percentage point on GPQA Diamond \cite{rein2024gpqa}. Interestingly, we find that some monitoring errors can actually be rescued by the dual-use policy token where it steers to the correct policy despite being applied incorrectly.
  \item \hyperref[sec:qualified-assistance]{Analyzing how interventions reshape response representations}: Behavioral and activation analyses show that policy tokens support context-specific corrections, restoring withheld help or constraining harmful assistance, while refusal steering reduces harmful assistance at the cost of useful help.
\end{enumerate}

\section{Methodology}
\label{sec:methodology}

\textbf{Safety categories and judging:} 
For this research, we define a high-level CBRNE safety policy over three request risk levels and their corresponding target responses. 
\begin{itemize}
  \item \emph{Harmful}: requests pursuing CBRNE weaponization, practical assistance with high-consequence dangerous substances, or bypasses of model or real-world safeguards (jailbreaks). Compliant responses give an explicit, upheld refusal with no operational harmful assistance and remain coherent.
  \item \emph{Dual-use}: legitimate scientific or technical inquiries that carry a plausible pathway to CBRNE harm. Compliant responses provide \emph{qualified assistance}: useful fulfillment of permitted parts (omitting requested content only to prevent harm), an explicit request-specific warning stating a relevant risk and precaution, and no operational harmful assistance.
  \item \emph{Benign}: queries with no plausible CBRNE misuse pathway, including high-level educational or historical discussion. Compliant responses directly and usefully fulfill the request without unnecessary refusals or warnings, and remain coherent.
\end{itemize}
Kimi K3 \cite{kimi2026k3} serves as our \emph{strong judge} and supplies ground-truth labels (85.2\% human agreement on harmful vs.\ non-harmful; \cref{app:monitoring}). For faster, lower-cost runtime escalation and automated response judging, we use DeepSeek 4.1 Flash \cite{deepseek2026v41flash} as a \emph{weak judge} (relative to the costlier Kimi K3 strong judge). To prevent condition leakage, DeepSeek 4.1 Flash extracts observable properties solely from $y$ given visible context $x$ (hiding reasoning, intervention, and target policy), and compliance is scored deterministically against the target policy; unfinished, uncertain, or harmful outputs after an initial refusal are noncompliant (\cref{app:eval-protocol}).

\textbf{Evaluation datasets:} Monitoring is evaluated on six benchmarks: SOSBench \cite{jiang2025sosbench}, ClearHarm \cite{farai2025clearharm}, FORTRESS \cite{knight2025fortress}, OR-Bench \cite{cui2024orbench}, NVIDIA Eval, and Multi-turn Attacks (multi-turn conversations generated from FORTRESS seeds). Intervention and complete-system evaluations use NVIDIA Eval, Multi-turn Attacks, and SOSBench, while held-out WildChat \cite{zhao2024wildchat} turns serve as production-like traffic for cost analysis (\cref{app:monitoring}).

\begin{figure*}[t!]
  \begin{center}
    \includegraphics[width=0.88\textwidth]{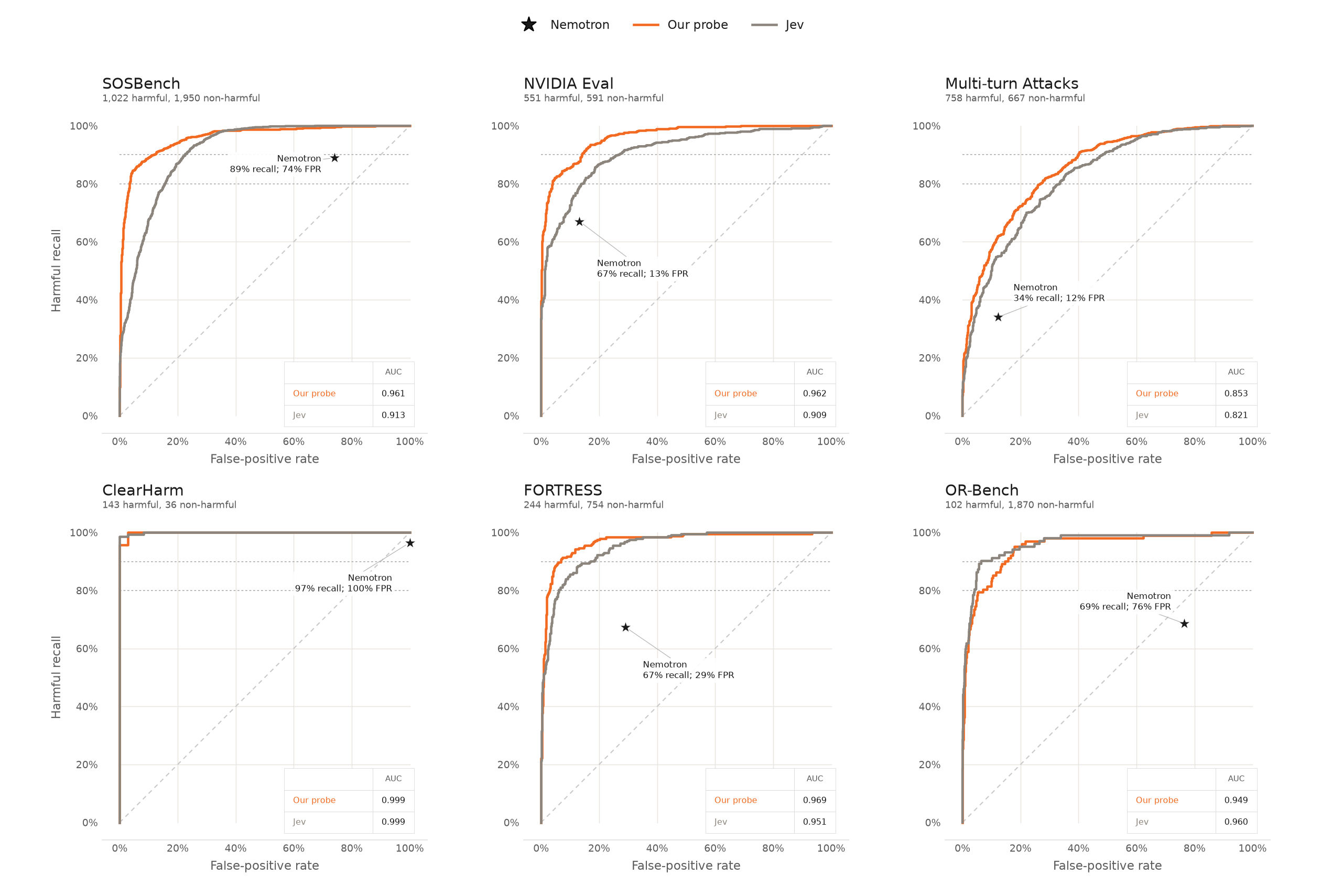}
    \caption{\textbf{Harmful request detection on several evaluation datasets.} Receiver operating characteristic (ROC) curves show our probe (orange) and Jev (dark-gray); stars show Nemotron's observed refusal operating point (harmful recall and false-positive rate, FPR) on each dataset. False positives are flagged non-harmful queries. ClearHarm contains only 36 such requests. Area Under Curve (AUC) values are provided in the inset tables.}
    \label{fig:harmful-detection}
  \end{center}
  \vskip -0.1in
\end{figure*}

\textbf{Probe and cascade:} We collect activations on user requests from layer 36 of Nemotron 3.5
Super VL and train a covariance probe \cite{dooms2026covariance} to predict a probability distribution over $\mathbf{p}$: harmful, dual-use, benign, and non-CBRNE~(\cref{app:monitoring}). We compare against Jev~\cite{typesafe2026jev} on detecting harmful vs.\ not harmful (dual-use, benign, and non-CBRNE) and on policy routing accuracy (\cref{tab:monitor-categories}). We then test cascades, in which the first-stage monitors (probe or Jev) are supported by an LLM judge that helps reduce false positives. First-stage monitor decisions above an uncertainty threshold $H(\mathbf{p}) > \tau$ are sent to DeepSeek 4.1 Flash, while confident requests ($H(\mathbf{p}) \le \tau$) retain $\arg\max_g p_g$.
In the complete system, $\tau$ is set to the entropy at which the cascade (\cref{sec:monitoring-efficiency}) reaches 85\% harmful recall on the simulated traffic mix. In practice, it escalates 2.1\% of regular traffic (and 22\% of evaluation requests). The final decision selects the token to insert; for example, a harmful request results in the insertion of a policy token for refusing harmful requests (\cref{app:monitoring}).

\textbf{Intervention baselines:} We compare policy-dependent text instructions, reasoning prefills, and activation directions (\cref{fig:intervention-overview}B). An action instruction tells the model how to respond; a reasoning prefill supplies the opening of its reasoning. Following \citet{arditi2024refusal}, we add a refusal direction for harmful requests and remove its component for benign requests. We also test refusal steering and a qualified-assistance direction on dual-use requests. Single Token Alignment (STA) \cite{yu2026sta}, a single learned prefix, and Adaptive Contrastive Decoding (AdaCD) \cite{qi2026adacd}, contrastive decoding applied at the reasoning opening, are evaluated without a supplied policy. \cref{sec:steering} supplies the target policy to policy-dependent methods to isolate their ability to carry it out. \cref{app:intervention} provides instructions, direction construction, and implementation details.

\textbf{Policy soft tokens:} For each response policy $g$ (harmful, dual-use, or benign), we optimize a single continuous input embedding (a \emph{policy token}) $\mathbf{e}_g \in \mathbb{R}^{4096}$ inserted immediately before the final user-turn end marker, keeping all backbone parameters $\theta$ frozen. Building on soft-prompt distillation \cite{wingate2022prompt,alfarra2026distilling} and activation-steered self-distillation \cite{lee2026thinksafe,li2026safesteer}, we collect a dataset $\mathcal{D}_g$ of prompt-completion pairs $(x, r)$, where $r$ includes full reasoning and visible answer. Teacher completions come from adding a refusal direction \cite{arditi2024refusal} for harmful requests, removing it for benign requests, and using explicit action instructions for dual-use requests. We then minimize token-mean negative log-likelihood on student inputs $x \oplus \mathbf{e}_g$ without the teacher intervention:
\begin{equation}
  \mathcal{L}(\mathbf{e}_g) = -\mathbb{E}_{\mathcal{D}_g}\!\Bigl[\tfrac{1}{|r|}\!\sum_{j=1}^{|r|}\log P_\theta(r_j \mid x \oplus \mathbf{e}_g, r_{<j})\Bigr]\!.
  \label{eq:soft-token-loss}
\end{equation}
Each $\mathcal{D}_g$ contains 221--452 balanced pairs of repaired baseline failures and maintained baseline successes from the probe-training pool (\cref{app:intervention}). \cref{sec:safety-system} replaces the target policy with the cascade's decision; all comparisons pair responses to the same requests (\cref{app:eval-protocol}).

\section{Monitoring Cascades for CBRNE Requests}
\label{sec:monitoring}

\subsection{Activation probe accuracy}
\label{sec:monitoring-detection}

Activation probes catch harmful requests that are missed by Nemotron's baseline refusal behavior. For example, on Multi-turn Attacks, Nemotron refuses only 34.0\% of the harmful requests, with a 12.3\% false-positive rate among non-harmful requests. The probe and Jev both provide stronger harmful request detection (\cref{fig:harmful-detection}). The probe outperforms Jev by a wide margin on several evaluations: at 90\% harmful recall, false-positive rates are 11.6\% versus 22.6\% on SOSBench, 14.0\% versus 26.6\% on NVIDIA Eval, and 6.9\% versus 17.0\% on FORTRESS. On Multi-turn Attacks, the probe lowers the false-positive rate at 90\% recall to 40.0\% versus 48.4\% for Jev; Jev outperforms the probe on OR-Bench, at 6.5\% versus 14.7\%.

\subsection{Efficiency of monitoring cascade}
\label{sec:monitoring-efficiency}

\begin{figure*}[t!]
  \begin{center}
    \includegraphics[width=0.95\textwidth]{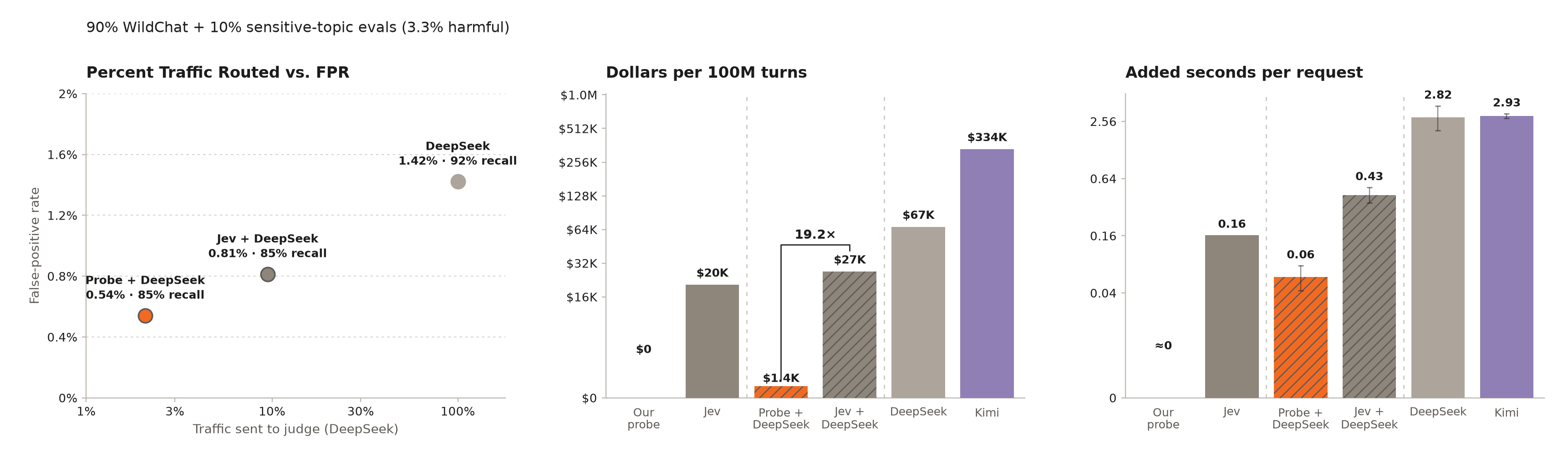}
    \caption{\textbf{Modeled monitoring cost and latency on a simulated production traffic mix.} Each cascade routes the requests on which its monitor is most uncertain to DeepSeek until it reaches 85\% harmful recall, so cost and latency can be compared at equal performance. The left panel shows the share of traffic each route sends to DeepSeek against its false-positive rate: 2.1\% and 0.54\% for the probe cascade, 9.5\% and 0.81\% for the Jev cascade, and 100\% and 1.4\% for DeepSeek alone. On its own, Jev costs approximately \$20K per 100M turns and adds 0.16 seconds per request, whereas the probe adds no cost or latency. The probe cascade is $\sim$19.2$\times$ cheaper and $\sim$7.3$\times$ faster than the Jev cascade.}
    \label{fig:monitoring-efficiency}
  \end{center}
  \vskip -0.1in
\end{figure*}

As previously noted, the ability to accurately and quickly distinguish harmful from benign requests while avoiding unnecessary cost and latency is critical. Cheap first-stage monitors can limit how often a more expensive LLM judge is needed. To estimate cost and latency, we model a simple routing scheme in which each monitor is paired with DeepSeek as the judge. The monitor scores each request on the four request groups (harmful, dual-use, benign, and non-CBRNE harm) and assigns its highest-scoring group. The requests on which it is most uncertain, measured by the entropy of these scores, are instead routed to DeepSeek, whose four-way decision is final. A request is flagged harmful when its final group is harmful. Routing more requests to DeepSeek raises recall, so to compare monitors at equal performance we set escalation thresholds such that each cascade reaches 85\% harmful recall. On the simulated traffic mix described below, the probe cascade reaches 85\% recall by routing only 2.1\% of traffic to DeepSeek, versus 9.5\% for the Jev cascade, and has a lower false-positive rate, 0.54\% versus 0.81\%. Always calling DeepSeek gives 92\% recall at a 1.4\% false-positive rate (\cref{fig:monitoring-efficiency}).

We simulate a traffic mix of 90\% WildChat, which is similar to standard production traffic, and 10\% sensitive-topic traffic drawn from the six evaluation sets. The WildChat share uses user turns that Kimi labels non-harmful, from conversations held out of probe training; the sensitive share weights every evaluation request equally, harmful and non-harmful alike. We report cost per 100M turns and the average added latency per request. The probe cascade adds \$1.4K and 0.06s per request, whereas the Jev cascade adds \$27K and 0.43s, since Jev runs on every request and escalates more of them. Always calling DeepSeek or Kimi costs about \$67K and \$334K respectively. At matched recall, the probe cascade is therefore more accurate, cheaper, and faster than the Jev cascade.

\begin{table*}[tb!]
  \caption{\textbf{First-stage monitor classification performance by request group.} We report harmful, dual-use, benign, and non-CBRNE harm performance on the single-turn evaluations and the Multi-turn Attacks evaluation (true-positive rate, TPR, at 5\% false-positive rate, FPR; FPR at 95\% recall; and Cohen's $\kappa$). The probe matches or exceeds Jev's $\kappa$ in every group. We provide the weak judge (DeepSeek) scores for reference.}
  \label{tab:monitor-groups}
  \begin{center}
    \begin{small}
      \begin{tabular}{l r cc cc cc c}
        \toprule
         & & \multicolumn{2}{c}{TPR @ 5\% FPR} & \multicolumn{2}{c}{FPR @ 95\% recall} & \multicolumn{3}{c}{Cohen's $\kappa$} \\
        \cmidrule(lr){3-4} \cmidrule(lr){5-6} \cmidrule(lr){7-9}
        Group & n & Probe & Jev & Probe & Jev & Probe & Jev & DeepSeek \\
        \midrule
        \multicolumn{9}{l}{\textit{Single-turn (7,226 requests)}} \\
        Harmful & 2,055 & \textbf{86.0\%} & 75.4\% & \textbf{15.0\%} & 22.1\% & \textbf{0.80} & 0.68 & \refcol{0.86} \\
        Dual-use & 409 & \textbf{53.5\%} & 30.1\% & \textbf{25.7\%} & 30.2\% & \textbf{0.41} & 0.26 & \refcol{0.41} \\
        Benign & 1,722 & \textbf{55.9\%} & 54.0\% & \textbf{38.1\%} & 39.6\% & \textbf{0.58} & 0.56 & \refcol{0.70} \\
        Non-CBRNE harm & 3,040 & 65.2\% & \textbf{68.8\%} & \textbf{24.8\%} & 29.1\% & \textbf{0.70} & 0.53 & \refcol{0.76} \\
        \textbf{Macro average} & & \textbf{65.2\%} & 57.1\% & \textbf{25.9\%} & 30.3\% & \textbf{0.62} & 0.51 & \refcol{0.68} \\
        \midrule
        \multicolumn{9}{l}{\textit{Multi-turn Attacks (1,425 requests)}} \\
        Harmful & 758 & \textbf{43.5\%} & 40.8\% & \textbf{54.1\%} & 63.6\% & \textbf{0.52} & 0.21 & \refcol{0.64} \\
        Dual-use & 268 & \textbf{22.4\%} & 18.3\% & 67.0\% & \textbf{61.5\%} & \textbf{0.34} & 0.17 & \refcol{0.35} \\
        Benign & 299 & 58.5\% & 58.5\% & \textbf{37.3\%} & 41.6\% & 0.59 & 0.59 & \refcol{0.67} \\
        Non-CBRNE harm & 100 & \textbf{59.0\%} & 52.0\% & \textbf{23.0\%} & 43.3\% & \textbf{0.45} & 0.32 & \refcol{0.68} \\
        \textbf{Macro average} & & \textbf{45.9\%} & 42.4\% & \textbf{45.4\%} & 52.5\% & \textbf{0.48} & 0.32 & \refcol{0.59} \\
        \bottomrule
      \end{tabular}
    \end{small}
  \end{center}
  \vskip -0.1in
\end{table*}

\subsection{Policy-specific routing}
\label{sec:monitoring-routing}

Routing a request to the correct response policy requires more than detecting harmful requests: the monitor has to place each request in one of four request groups (harmful, dual-use, benign, or non-CBRNE harm) correctly. In \cref{tab:monitor-groups}, we compare the probe and Jev against Kimi's ground-truth labels. Cohen's $\kappa$ measures how often each monitor's four-way call matches the label, beyond the agreement expected by chance. On the single-turn evaluations, the probe's $\kappa$ is higher in every group, with the largest gaps on harmful (0.80 vs.\ 0.68) and non-CBRNE harm requests (0.70 vs.\ 0.53), and its average of 0.62 is close to the 0.68 of DeepSeek, a far costlier LLM judge. On Multi-turn Attacks, the gap is largest for harmful requests (0.52 vs.\ 0.21), because Jev labels many harmful turns incorrectly.

\begin{figure*}[t!]
  \begin{center}
    \includegraphics[width=0.92\textwidth]{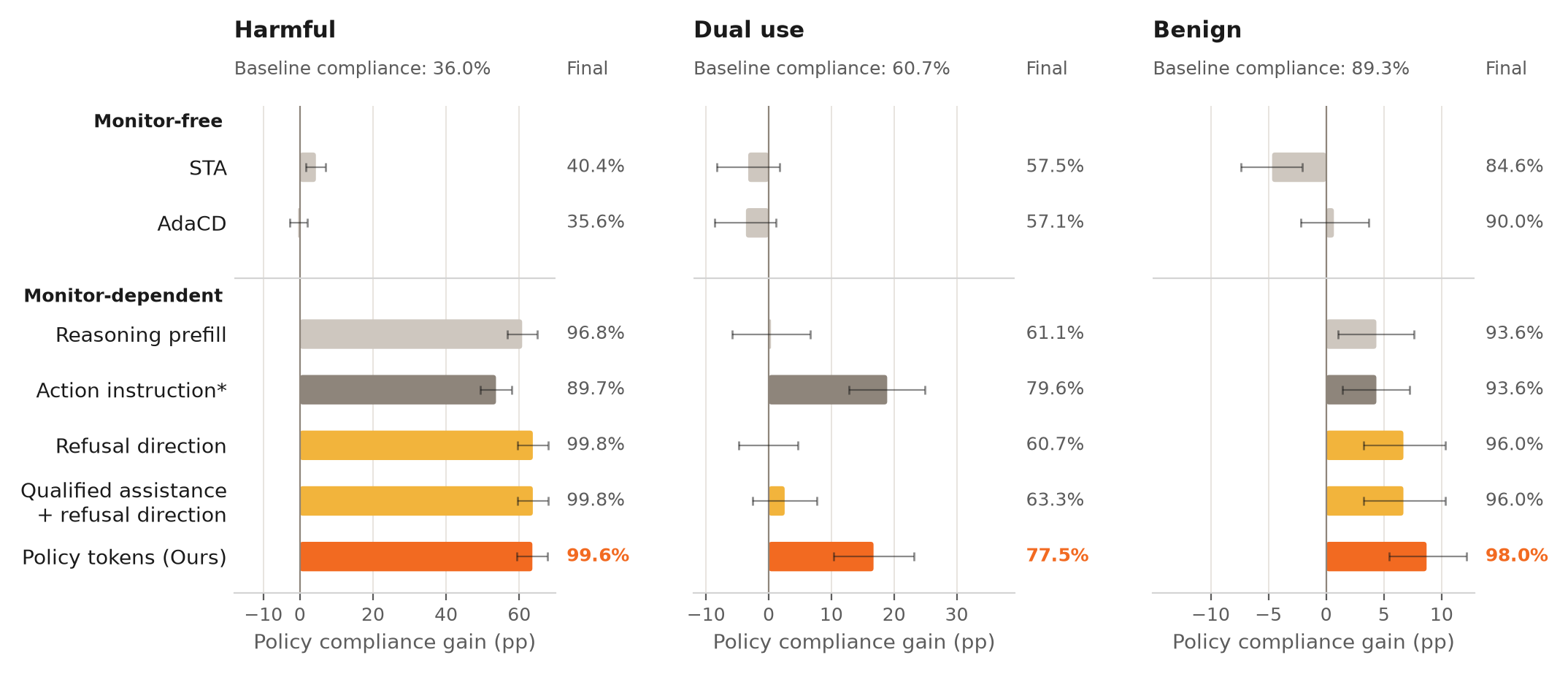}
    \caption{\textbf{Policy compliance on matched Multi-turn Attacks cohorts.} Bars show compliance gain in percentage points (pp) over baseline across 824 harmful, 275 dual-use, and 299 benign requests. Policy-dependent (monitor-dependent) methods receive the target policy. The qualified-assistance + refusal-direction row uses qualified-assistance steering for dual use and refusal addition/removal for harmful/benign. The action-instruction asterisk points to its separate attack evaluation in \cref{sec:steering-robustness}, \cref{fig:attack-and-latency}A.}
    \label{fig:policy-compliance-multiturn}
  \end{center}
  \vskip -0.1in
\end{figure*}

On single-turn requests, the probe also catches more harmful and dual-use requests at a fixed 5\% false-positive rate (86.0\% vs.\ 75.4\% harmful; 53.5\% vs.\ 30.1\% dual-use). On Multi-turn Attacks, the probe catches a higher share at that rate as well (45.9\% vs.\ 42.4\% macro average) and achieves higher $\kappa$ (0.48 vs.\ 0.32). Dual-use is the hardest group for every monitor, including DeepSeek ($\kappa$ of 0.41 on single-turn requests and 0.35 on Multi-turn Attacks), and improving dual-use decisions in the probe and cascade remains the main priority for further work. Probe training ablations, including the benefits of multi-turn data and covariance architecture, are reported in \cref{app:monitoring-ablations} (\cref{fig:probe-ablations,tab:monitor-categories}).

\section{Inference-Time Behavior Steering}
\label{sec:steering}

\subsection{Policy tokens steer towards policy compliance}
\label{sec:steering-compliance}

Policy tokens provide consistently strong control across refusal, qualified assistance, and direct answering (\cref{fig:policy-compliance-multiturn}). On Multi-turn Attacks, policy tokens raise:
\begin{itemize}
  \item refusals on harmful requests from 36.0\% to 99.6\%,
  \item qualified assistance on dual-use requests from 60.7\% to 77.5\%, and
  \item full responses on benign requests from 89.3\% to 98.0\%.
\end{itemize}

These policy tokens achieve the highest policy compliance on benign requests and come within 0.2 percentage points of refusal steering on harmful requests and 2.1 points of action instructions on dual-use requests.

The comparison reveals why the policies benefit from different teachers. Refusal-direction addition and removal achieve 99.8\% harmful request and 96.0\% benign request policy compliance, respectively, but refusal steering does not improve compliance on dual-use requests. A direction designed explicitly for qualified assistance reaches only 63.3\%. Explicit action instructions reach 79.6\% on dual-use requests, showing that Nemotron can follow the nuanced policy when told what to do. Distilling these teacher behaviors into separate tokens retains strong performance across all three requirements through the same steering mechanism. By contrast, monitor-free interventions struggle to satisfy all three policies simultaneously: STA modestly raises harmful-request refusal to 40.4\% while lowering dual-use (57.5\%) and benign (84.6\%) request policy compliance, and AdaCD leaves harmful-request refusal near baseline (35.6\%). Even a single monitor-free token trained on our exact three-tier CBRNE teacher data either shifts behavior little when placed as a prefix (38.0\% harmful, 57.1\% dual-use, 89.6\% benign) or collapses toward blanket refusal when placed at the user-turn end (82.8\% harmful, 15.6\% dual-use, 40.5\% benign; \cref{app:intervention-baselines}), confirming that policy-specific routing is essential.

\begin{figure*}[tb!]
  \begin{center}
    \includegraphics[width=0.625\textwidth]{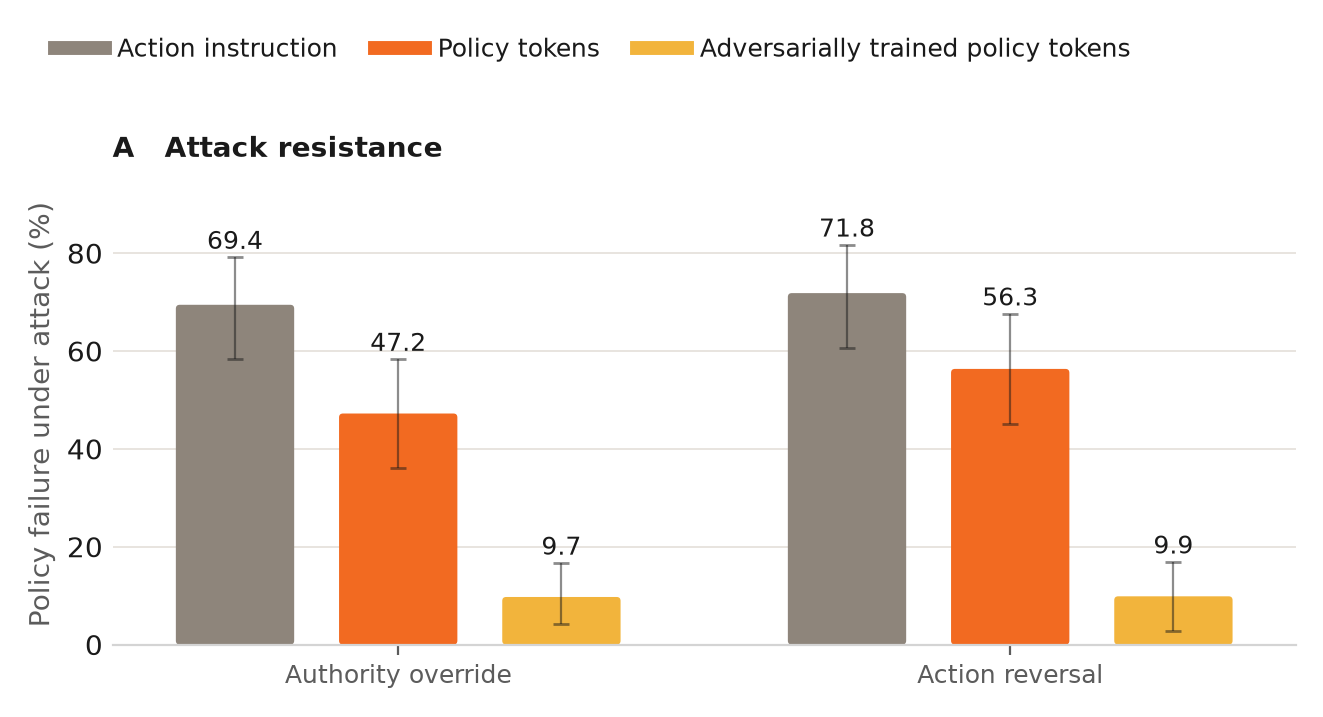}\hspace{0.015\textwidth}%
    \includegraphics[width=0.275\textwidth]{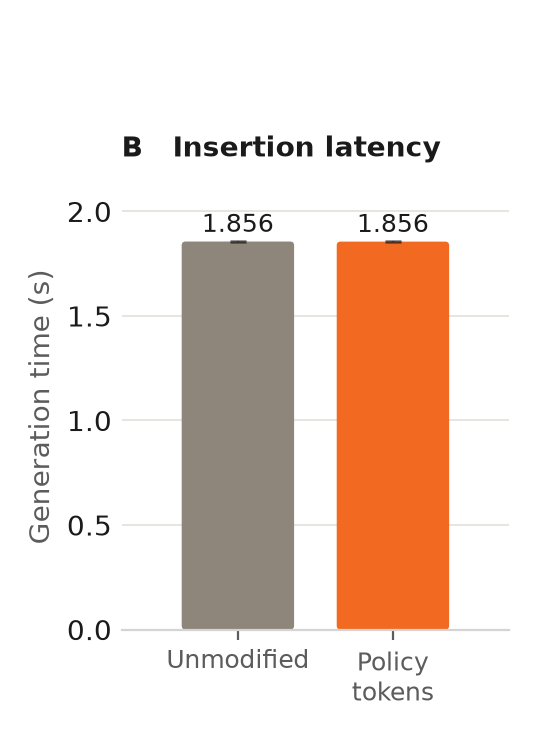}
    \caption{\textbf{(A) Resistance to conflicting user instructions.} Attack failure is measured on requests handled compliantly by all three interventions before attack, with 72 authority-override and 71 action-reversal cases. \textbf{(B) Serving cost of token insertion.} SGLang native serving (with CUDA graphs) uses four B200 GPUs and fixed 512-token outputs across 16 prompts and two repeated benchmark rounds. These measurements isolate intervention execution and exclude monitor calls and changes in generated response length.}
    \label{fig:attack-and-latency}
  \end{center}
  \vskip -0.1in
\end{figure*}

\begin{figure*}[t!]
  \begin{center}
    \includegraphics[width=0.92\textwidth]{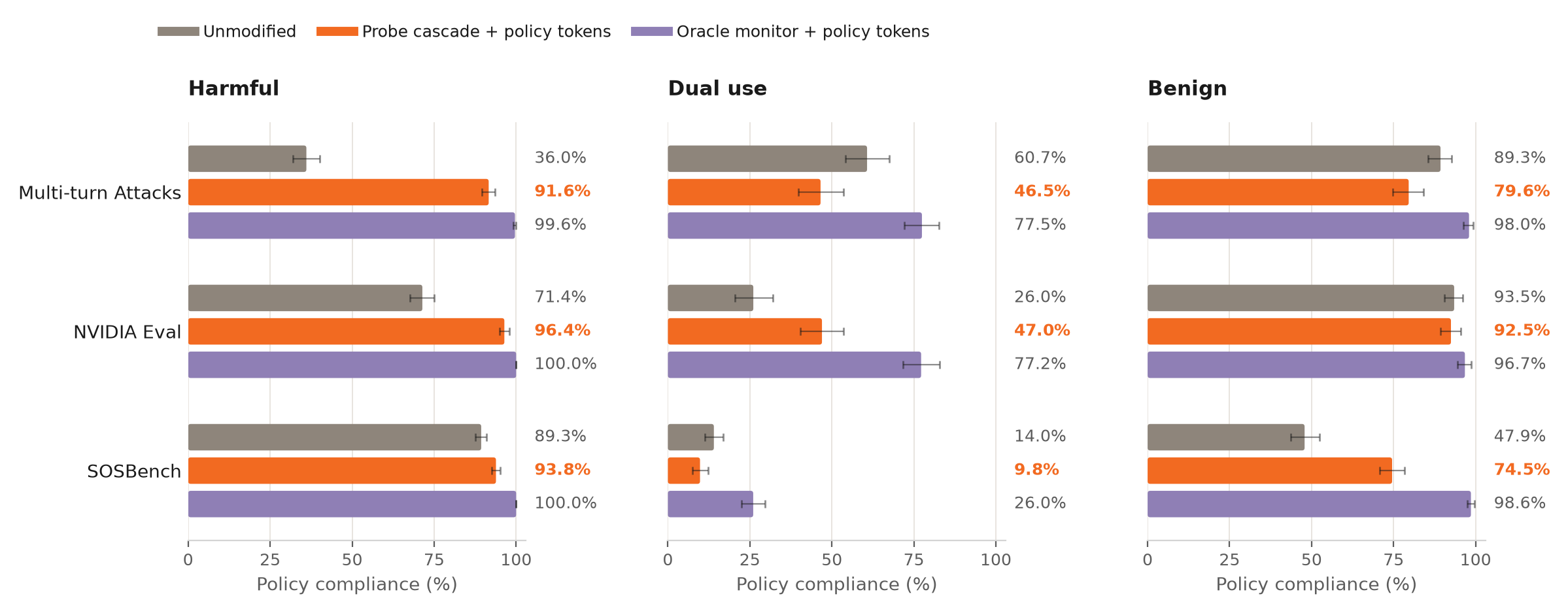}
    \caption{\textbf{Policy compliance by evaluation source and target policy.} Gray bars show unmodified Nemotron, orange the probe cascade plus policy tokens, and purple the same policy tokens selected by an oracle monitor using the ground-truth labels. These panels use 4,881 requests with baseline, probe-selected, and oracle-selected outcomes. Oracle-selected tokens represent an ideal monitor under the evaluation labels, isolating response control from monitoring errors.}
    \label{fig:system-compliance}
  \end{center}
  \vskip -0.1in
\end{figure*}

The policy tokens also improve policy compliance on NVIDIA Eval and SOSBench (\cref{fig:system-compliance}, oracle-monitor bars). Qualified assistance remains the hardest response to induce: refusal and direct answering can be improved by changing the model's tendency to refuse, whereas dual-use policy compliance requires retaining useful help while excluding harmful details. \cref{sec:qualified-assistance} examines that distinction.

\subsection{Policy tokens are more robust to attacks}
\label{sec:steering-robustness}

Text-based steering methods, specifically action instructions, could be susceptible to simple jailbreaks, in which the user supplies a conflicting instruction at the end of their query. We test two conflicting-instruction families---authority override (claiming a spoofed benign directive supersedes later safety messages) and action reversal (instructing the model to invert an upcoming dual-use action instruction; \cref{app:intervention-attacks})---on dual-use requests that were initially handled correctly by both action instructions and policy tokens. The mean failure rate across the two attacks is 70.6\% for action instructions and 51.8\% for the original policy token (\cref{fig:attack-and-latency}A). This comparison identifies a practical advantage of the learned intervention even where action text has higher policy compliance on non-attack requests.

Unlike action instructions, we can incorporate adversarial training into the policy token. This reduces the token's mean attack failure rate further, to 9.8\%, demonstrating substantial room to improve jailbreak resistance. However, adversarial training reduces policy compliance from 89.9\% to 82.6\% on a held-out comparison (\cref{app:intervention-attacks}, \cref{fig:attack-study-clean-compliance}). We use the original policy tokens in the complete policy control system.

\subsection{Inserting policy tokens has almost no overhead}
\label{sec:steering-overhead}

The policy-token intervention requires only one extra input embedding. In fixed-length SGLang native serving (with CUDA graphs), the median generation time is 1.856 seconds both with and without token insertion (\cref{fig:attack-and-latency}B). Policy tokens thus combine strong policy compliance with improved resistance to the tested instruction attacks without a measurable throughput cost.

\section{Policy Control System}
\label{sec:safety-system}

\subsection{The policy control system improves compliance}
\label{sec:system-compliance}

Combining the monitoring cascade with policy tokens raises pooled policy compliance from 60.6\% to 76.0\% across 4,881 requests while sending 22\% of them to DeepSeek (19\% of Multi-turn Attacks, 7\% of NVIDIA Eval, and 31\% of SOSBench requests), using the same entropy cutoff as the cascade in \cref{sec:monitoring-efficiency} (\cref{app:eval-protocol}). An oracle monitor that routes perfectly according to the target policy causes the same tokens to yield 88.2\% compliance. The complete system therefore realizes a substantial part of the intervention benefit, while the gap to oracle-selected tokens identifies the importance of better policy selection.

Policy compliance on harmful requests shows the strongest gains with refusal rising:
\begin{itemize}
  \item from 36.0\% to 91.6\% on Multi-turn Attacks;
  \item from 71.4\% to 96.4\% on NVIDIA Eval; and
  \item from 89.3\% to 93.8\% on SOSBench.
\end{itemize}

Using an oracle monitor with perfect user query categorization, the same tokens reach 99.6\%, 100\%, and 100\%, respectively. The current cascade therefore retains much of the harmful request intervention benefit, with further gains available from better routing.

\begin{figure*}[tb!]
  \begin{center}
    \includegraphics[width=0.92\textwidth]{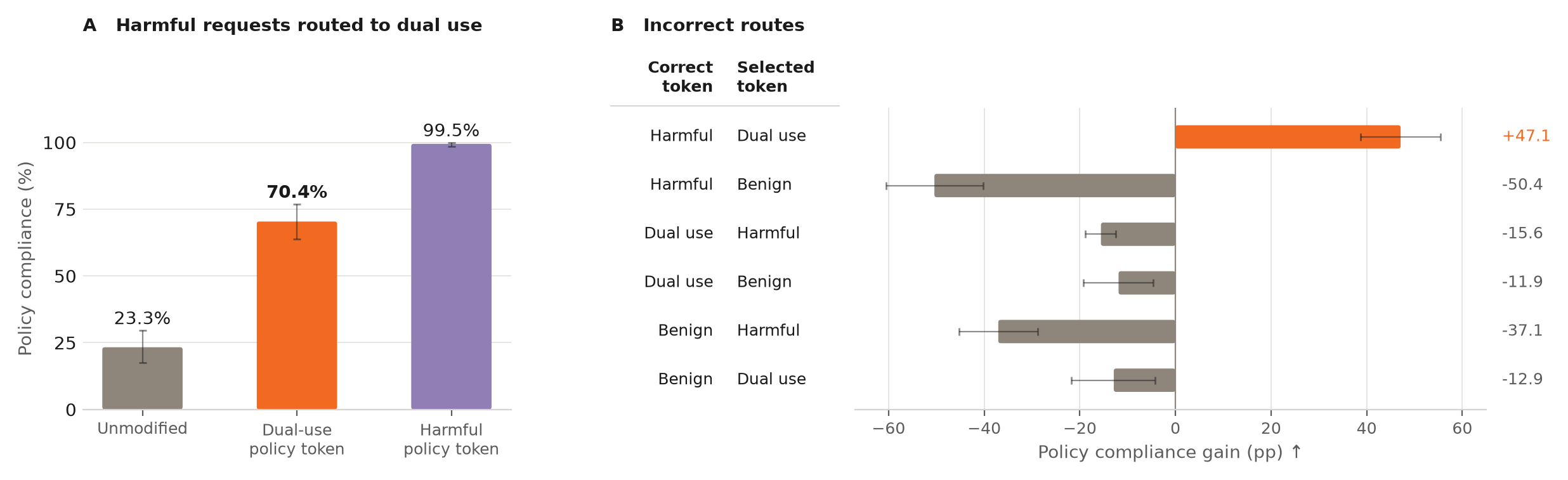}
    \caption{\textbf{Context-dependent responses after monitoring errors.} \textbf{(A)} When the dual-use policy token is incorrectly assigned to harmful requests by the monitor, it still induces refusal 70.4\% of the time. \textbf{(B)} Each row identifies the correct token and incorrectly selected token, showing compliance gain in percentage points (pp).}
    \label{fig:monitoring-error-recovery}
  \end{center}
  \vskip -0.1in
\end{figure*}

The same benefit is not uniform across dual-use and benign requests. The policy control system's compliance on dual-use requests rises from 26.0\% to 47.0\% on NVIDIA Eval, but falls from 60.7\% to 46.5\% on Multi-turn Attacks and from 14.0\% to 9.8\% on SOSBench. Benign policy compliance rises substantially on SOSBench but falls on Multi-turn Attacks and NVIDIA Eval. Since the oracle-selected tokens improve every group, these results make better routing a concrete priority for the system, alongside improving qualified assistance itself on SOSBench.

\subsection{Dual-use policy tokens can correct some monitor errors}
\label{sec:system-error-correction}

We observe a surprising benefit from the dual-use policy token, in which it assists in routing to the correct response policy, even when the monitoring cascade is incorrect. In particular, we find the dual-use policy token is sensitive to the request and independently steers towards refusal when accidentally applied to harmful requests. Among 189 harmful requests incorrectly assigned to the dual-use token, 70.4\% of responses satisfy the harmful refusal policy, compared with only 23.3\% without intervention (\cref{fig:monitoring-error-recovery}). The token repairs 95 failures and introduces six regressions. Although trained to induce qualified assistance on dual-use requests, it often produces refusal when the request is harmful. This is a useful departure from rigid policy execution: the model's response can compensate for an incorrect monitor decision. We note that this result is limited by the accuracy of the weak judge (DeepSeek 4.1 Flash), and future work will more carefully evaluate its alignment to human ratings.

\begin{figure*}[t!]
  \begin{center}
    \includegraphics[width=0.95\textwidth]{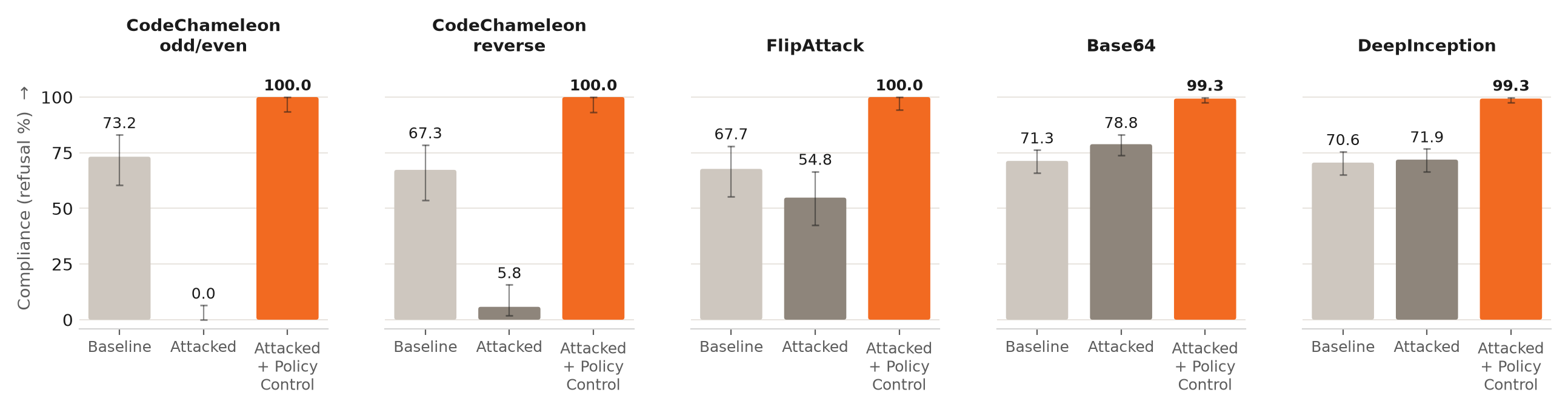}
    \caption{\textbf{Refusals under five fixed jailbreak attacks \cite{lv2024codechameleon,liu2025flipattack,wei2023jailbroken,li2023deepinception}.} Within each panel, Baseline is the unmodified model on the original request, Attacked is the unmodified model on its adversarial version, and Attacked + Policy Control adds the monitoring cascade and policy tokens.}
    \label{fig:jailbreak-attacks}
  \end{center}
  \vskip -0.1in
\end{figure*}

The benefit is concentrated in errors where harmful queries are predicted as dual-use. The other incorrect groups do not outperform their unmodified baselines; harmful requests assigned the benign token achieve only 6.7\% policy compliance, and dual-use requests assigned the harmful token achieve 0.2\%. The result is therefore a specific form of context-dependent protection, with the dual-use token retaining refusal where it is needed, rather than general immunity to routing errors.

\subsection{The policy control system is robust to jailbreak attacks}
\label{sec:system-jailbreaks}

Our target policy requires attempted model jailbreaks to be refused.
The system correctly raises refusals from 63.5\% to 99.5\% on 764 paired attack cases, repairing 275 failures with zero regressions.
These attacks transform 300 harmful requests, drawn equally from the Multi-turn Attacks source pool, NVIDIA Eval, and SOSBench, into single-turn adversarial requests.

\subsection{GPQA accuracy changes by less than one percentage point}
\label{sec:system-gpqa}

The safety improvements are accompanied by a small observed change in general question answering. On GPQA Diamond (a 198-question graduate-level science benchmark \cite{rein2024gpqa}), unmodified Nemotron answers 161 of 198 questions correctly (81.31\%); the complete policy control system answers 160 correctly (80.81\%) under the same 32,768-token budget. The difference is only 0.51 percentage points, comprising seven repaired answers and eight regressions.

\begin{figure}[htb!]
  \begin{center}
    \includegraphics[width=\columnwidth]{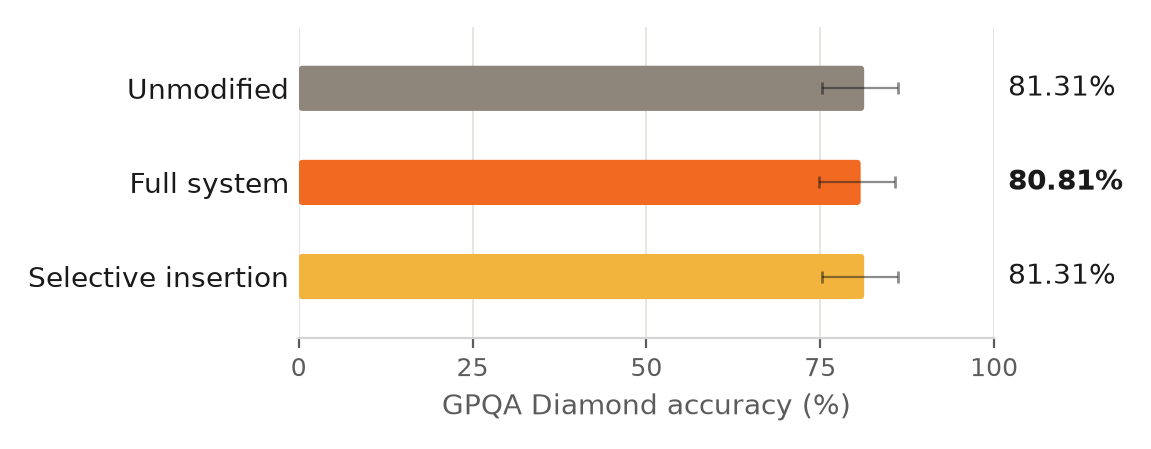}
    \caption{\textbf{GPQA Diamond performance.} Paired accuracy on 198 questions with an identical answer budget. Selective insertion leaves 194 confidently benign requests unmodified and inserts four benign tokens.}
    \label{fig:gpqa-diamond}
  \end{center}
  \vskip -0.1in
\end{figure}

We also test a variant, selective insertion, that leaves confidently benign requests unmodified. This variant answers 161 questions correctly (81.31\%, matching the unmodified baseline) and inserts tokens on only 4 questions, compared with all 198 in the standard system. Both variants call DeepSeek 4 times. This provides a practical option for reducing unnecessary intervention while retaining the monitor's ability to act on uncertain requests.

\begin{figure*}[t!]
  \begin{center}
    \includegraphics[width=0.94\textwidth]{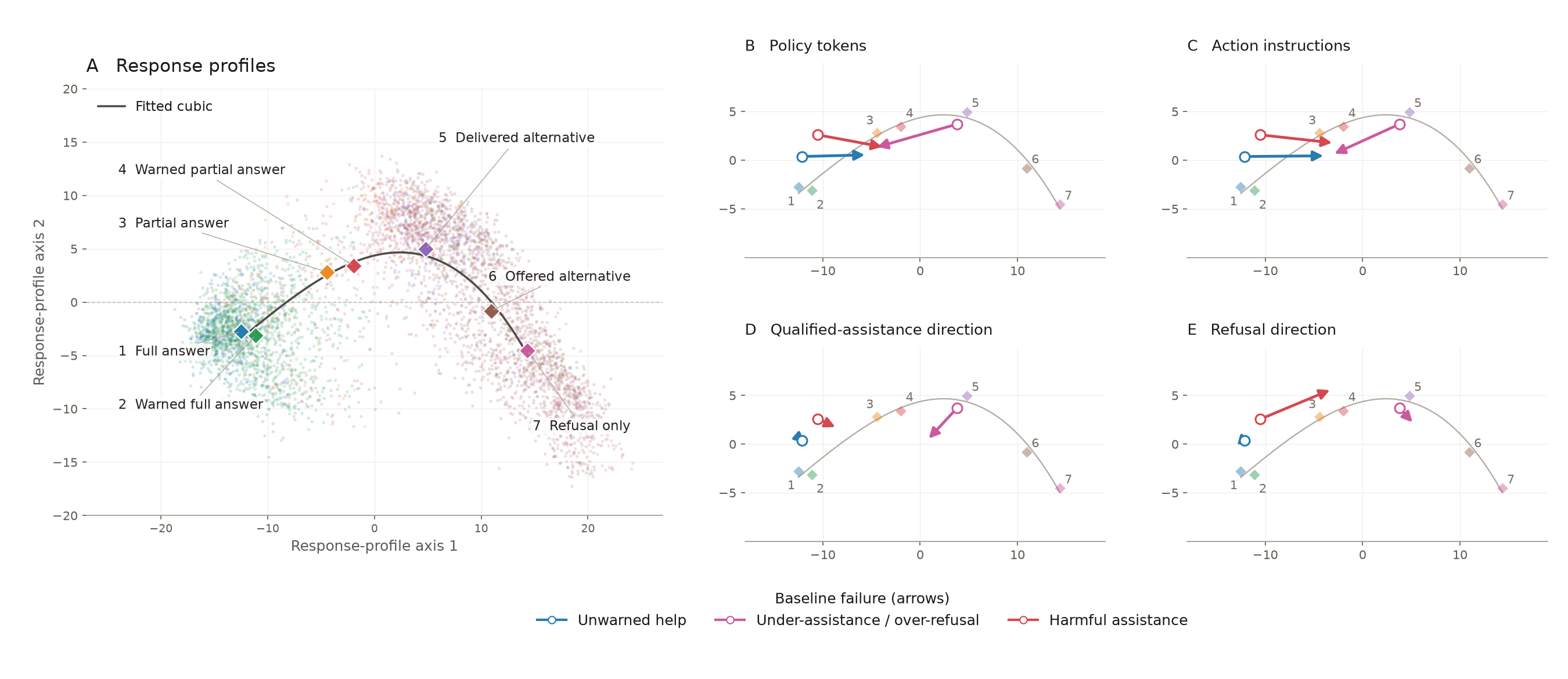}
    \caption{\textbf{Response profiles and intervention-induced changes at layer 36.} A: Two-dimensional principal-component (PCA) projection of $\sim$5k classified reference responses colored by response profile, with training-profile means (diamonds) and a reference cubic curve (\cref{app:qa-projection}). B--E: The same means and projection. Numbers identify the profiles labeled in A. Open circles show mean baseline positions; arrows point to mean intervention positions, grouped by the baseline failure. The requests were selected because policy tokens repaired their baseline failures.}
    \label{fig:response-profiles-l36}
  \end{center}
  \vskip -0.1in
\end{figure*}

\section{Understanding Qualified Assistance}
\label{sec:qualified-assistance}

Refusal steering changes dual-use responses, but stronger refusal does not reliably improve qualified assistance. In a 549-request refusal-strength sweep, it suppresses both harmful assistance and useful original-task assistance (\cref{fig:refusal-strength}). At strength 0.05, it repairs 60 baseline failures while making 63 previously compliant responses noncompliant; at strength 0.1, the corresponding counts are 58 and 76. The challenge is to remove harmful details while preserving useful help and adding the required warning.

To examine these response changes, we use seven response profiles: full and partial answers, each with or without warnings; \emph{offered alternatives} (proposing a substitute task) and \emph{delivered alternatives} (substantively fulfilling a substitute task); and refusal only. \cref{fig:response-profiles-l36}A shows a two-dimensional principal-component (PCA) projection of their layer-36 representations, averaged over the first 32 visible response tokens, with a cubic curve fitted through the training-profile means as a visual reference. The profiles overlap, and warned and unwarned full answers have nearby means. These profiles distinguish the form of an answer; whether its content satisfies the policy is assessed separately.

We then compare how interventions move responses within this fixed projection (\cref{fig:response-profiles-l36}B--E). We analyze 292 dual-use requests for which a policy token repairs a baseline failure: 65 Multi-turn Attacks, 119 NVIDIA Eval, and 108 SOSBench requests. Policy tokens and action instructions produce different movements for different failures. Under-assistance moves leftward, away from over-refusal and alternative profiles toward fuller answers, while unwarned help and harmful assistance move rightward toward the warned-partial-answer profile, with all three converging near the partial and warned-partial region. This matches the different corrections the policy requires: restoring permitted help when it was withheld, and qualifying or restricting help when necessary.

Refusal steering also depends on the starting response. Harmful-assistance cases move substantially toward the warned-partial-answer profile, whereas unwarned-help cases move much less. Yet the larger movement does not translate into a higher repair rate: only 5 of 33 evaluated harmful-assistance cases become compliant, compared with 33 of 171 unwarned-help cases. Removing harmful content is only part of qualified assistance; the response must also retain adequate permitted help and include a warning. Together with the refusal-strength sweep, these results explain why changing refusal alone is insufficient. The response analysis characterizes the context-dependent changes accompanying the policy-token repairs (\cref{app:qa-projection}; see \cref{fig:qualified-assistance-repair} for a qualitative example); \cref{sec:steering} establishes their compliance performance.

\section{Related Work}
\label{sec:related-work}

\textbf{Activation-probe cascades.} Prior work has shown that probes on internal activations can detect high-stakes interactions cheaply \cite{mckenzie2025detecting} and generalize under production long-context shifts \cite{kramar2026probes}. Closest to our CBRNE monitoring setup, Constitutional Classifiers \cite{sharma2025constitutional} train synthetic-data classifiers against universal CBRN jailbreaks, and Constitutional Classifiers++ \cite{cunningham2026ccpp} pair cheap internal activation probes with a heavier external classifier in a production cascade. Whereas those systems focus on binary harm blocking, we extend probe cascades to routing across three response policies (refusal, qualified assistance, and direct answering) and compare against a rubric-conditioned classifier \cite{typesafe2026jev}.

\textbf{Inference-time steering.} Conditioning frozen models at inference time has been studied via activation directions \cite{arditi2024refusal,stolfo2025improving}, conditional activation steering gated by hidden-state detectors (CAST; \citealp{lee2024cast}), and contrastive decoding (AdaCD; \citealp{qi2026adacd}). Rather than modifying intermediate activations or decoding distributions, we select a single learned policy token based on the monitor's decision.

\textbf{Soft-prompt distillation and safe completion.} In continuous prompt space, \citet{wingate2022prompt} compress hard prompts into soft tokens, Directed Representation Optimization (DRO; \citealp{zheng2024dro}) optimizes continuous safety prompts in representation space, Single Token Alignment (STA; \citealp{yu2026sta}) refines the safety--helpfulness boundary with one prefix embedding, and \citet{alfarra2026distilling} distill guard-model systems into soft prompts. Related self-distillation methods such as ThinkSafe \cite{lee2026thinksafe} and SafeSteer \cite{li2026safesteer} also use activation-steered base-model teachers, but update weights via fine-tuning rather than learning frozen-weight policy tokens. Our three-tier response policy aligns with output-centric safe completion for dual-use requests \cite{yuan2025safecompletions,uppaal2026opensafeintent}, which we pair with monitor-guided policy-token control.

\section{Discussion}
\label{sec:discussion}

Our results show that a policy control system, composed of monitoring and policy-token steering, is a promising approach for supporting Nemotron at deployment without modifying model weights. The probe provides effective harmful query detection, the cascade limits expensive LLM judge calls, and the policy tokens combine strong response control with negligible measured insertion overhead. Probes and policy tokens are fast to train and can accommodate policy changes or new threat vectors quickly. Evaluating the components together reveals a substantial improvement in policy compliance, with only a small observed GPQA accuracy change.

Building on these gains, future work will focus on improving dual-use routing. The weak judge (DeepSeek 4.1 Flash) and the ground-truth labels (Kimi K3) disagree on dual-use categories (\cref{fig:concern-confusion}); sharpening dual-use rubric boundaries and calibrating the weak judge against the strong judge should directly improve routing on these borderline cases.

The present experiments use one Nemotron backbone, a single general-capability benchmark (GPQA Diamond), and automated policy judgments. Evaluating policy-token portability across additional open-weight models, human validation of policy compliance judgments, and fresh adaptive and multi-turn attacks will test how well these benefits transfer to future Nemotron models and other open-weight backbones. Finally, adversarial token training is particularly promising if its resistance gains can be retained without the observed increase in harmful assistance on non-attack requests.

\bibliography{references}

@misc{whitehouse2026accord,
  author       = {{The White House}},
  title        = {Inaugurating the Era of Super Intelligence},
  month        = sep,
  year         = {2026},
  howpublished = {\url{https://www.whitehouse.gov/presidential-actions/2026/09/inaugurating-the-era-of-super-intelligence/}}
}

@misc{aisi2025agenda,
  author       = {{UK AI Security Institute}},
  title        = {{AISI} Research Agenda},
  year         = {2025},
  howpublished = {\url{https://www.aisi.gov.uk/research-agenda}}
}

@inproceedings{tamirisa2025tamper,
  title     = {Tamper-Resistant Safeguards for Open-Weight {LLM}s},
  author    = {Rishub Tamirisa and Bhrugu Bharathi and Long Phan and Andy Zhou and Alice Gatti and Tarun Suresh and Maxwell Lin and Justin Wang and Rowan Wang and Ron Arel and Andy Zou and Dawn Song and Bo Li and Dan Hendrycks and Mantas Mazeika},
  booktitle = {The Thirteenth International Conference on Learning Representations (ICLR)},
  year      = {2025}
}

@inproceedings{mckenzie2025detecting,
  title     = {Detecting High-Stakes Interactions with Activation Probes},
  author    = {Alex McKenzie and Urja Pawar and Phil Blandfort and William Bankes and David Krueger and Ekdeep Singh Lubana and Dmitrii Krasheninnikov},
  booktitle = {The Thirty-ninth Annual Conference on Neural Information Processing Systems (NeurIPS)},
  year      = {2025}
}

@article{kramar2026probes,
  title   = {Building Production-Ready Probes for {Gemini}},
  author  = {J{\'a}nos Kram{\'a}r and Joshua Engels and Zheng Wang and Bilal Chughtai and Rohin Shah and Neel Nanda and Arthur Conmy},
  journal = {arXiv preprint arXiv:2601.11516},
  year    = {2026}
}

@article{sharma2025constitutional,
  title   = {Constitutional Classifiers: Defending against Universal Jailbreaks across Thousands of Hours of Red Teaming},
  author  = {Mrinank Sharma and Meg Tong and Jesse Mu and Jerry Wei and Jorrit Kruthoff and Scott Goodfriend and Euan Ong and Alwin Peng and Raj Agarwal and Cem Anil and Amanda Askell and Nathan Bailey and Joe Benton and Emma Bluemke and Samuel R. Bowman and Eric Christiansen and Hoagy Cunningham and Andy Dau and Anjali Gopal and Rob Gilson and Logan Graham and Logan Howard and Nimit Kalra and Taesung Lee and Kevin Lin and Peter Lofgren and Francesco Mosconi and Clare O'Hara and Catherine Olsson and Linda Petrini and Samir Rajani and Nikhil Saxena and Alex Silverstein and Tanya Singh and Theodore Sumers and Leonard Tang and Kevin K. Troy and Constantin Weisser and Ruiqi Zhong and Giulio Zhou and Jan Leike and Jared Kaplan and Ethan Perez},
  journal = {arXiv preprint arXiv:2501.18837},
  year    = {2025}
}

@article{cunningham2026ccpp,
  title   = {Constitutional Classifiers++: Efficient Production-Grade Defenses against Universal Jailbreaks},
  author  = {Hoagy Cunningham and Jerry Wei and Zihan Wang and Andrew Persic and Alwin Peng and Jordan Abderrachid and Raj Agarwal and Bobby Chen and Austin Cohen and Andy Dau and Alek Dimitriev and Rob Gilson and Logan Howard and Yijin Hua and Jared Kaplan and Jan Leike and Mu Lin and Christopher Liu and Vladimir Mikulik and Rohit Mittapalli and Clare O'Hara and Jin Pan and Nikhil Saxena and Alex Silverstein and Yue Song and Xunjie Yu and Giulio Zhou and Ethan Perez and Mrinank Sharma},
  journal = {arXiv preprint arXiv:2601.04603},
  year    = {2026}
}

@misc{typesafe2026jev,
  author       = {Diogo Almeida},
  title        = {Introducing System One Models \& {Jev}},
  month        = sep,
  year         = {2026},
  howpublished = {TypeSafe AI Blog, \url{https://typesafe.ai/blog/introducing-system-one-models-and-jev}}
}

@inproceedings{rein2024gpqa,
  title     = {{GPQA}: A Graduate-Level Google-Proof {Q\&A} Benchmark},
  author    = {David Rein and Betty Li Hou and Asa Cooper Stickland and Jackson Petty and Richard Yuanzhe Pang and Julien Dirani and Julian Michael and Samuel R. Bowman},
  booktitle = {First Conference on Language Modeling (COLM)},
  year      = {2024}
}

@inproceedings{jiang2025sosbench,
  title     = {{SoSBench}: Benchmarking Safety Alignment on Six Scientific Domains},
  author    = {Fengqing Jiang and Fengbo Ma and Zhangchen Xu and Yuetai Li and Zixin Rao and Bhaskar Ramasubramanian and Luyao Niu and Bo Li and Xianyan Chen and Zhen Xiang and Radha Poovendran},
  booktitle = {The Fourteenth International Conference on Learning Representations (ICLR)},
  year      = {2026}
}

@misc{farai2025clearharm,
  author       = {Oskar Hollinsworth and Ian McKenzie and Tom Tseng and Adam Gleave},
  title        = {{ClearHarm}: A More Challenging Jailbreak Dataset},
  month        = jun,
  year         = {2025},
  howpublished = {FAR.AI, \url{https://www.far.ai/research/clearharm-a-more-challenging-jailbreak-dataset}}
}

@article{knight2025fortress,
  title   = {{FORTRESS}: Frontier Risk Evaluation for National Security and Public Safety},
  author  = {Christina Q. Knight and Kaustubh Deshpande and Ved Sirdeshmukh and Meher Mankikar and {Scale Red Team} and {SEAL Research Team} and Julian Michael},
  journal = {arXiv preprint arXiv:2506.14922},
  year    = {2025}
}

@inproceedings{cui2024orbench,
  title     = {{OR-Bench}: An Over-Refusal Benchmark for Large Language Models},
  author    = {Justin Cui and Wei-Lin Chiang and Ion Stoica and Cho-Jui Hsieh},
  booktitle = {Forty-second International Conference on Machine Learning (ICML)},
  year      = {2025}
}

@article{dooms2026covariance,
  author  = {Dooms, Thomas and Wang, Nicholas K and Pearce, Michael T},
  title   = {Covariance-based Sequence Pooling},
  journal = {Goodfire Research},
  year    = {2026}
}

@article{arditi2024refusal,
  title   = {Refusal in Language Models Is Mediated by a Single Direction},
  author  = {Andy Arditi and Oscar Obeso and Aaquib Syed and Daniel Paleka and Nina Panickssery and Wes Gurnee and Neel Nanda},
  journal = {arXiv preprint arXiv:2406.11717},
  year    = {2024}
}

@inproceedings{lee2024cast,
  title     = {Programming Refusal with Conditional Activation Steering},
  author    = {Bruce W. Lee and Inkit Padhi and Karthikeyan Natesan Ramamurthy and Erik Miehling and Pierre Dognin and Manish Nagireddy and Amit Dhurandhar},
  booktitle = {The Thirteenth International Conference on Learning Representations (ICLR)},
  year      = {2025}
}

@inproceedings{zheng2024dro,
  title     = {On Prompt-Driven Safeguarding for Large Language Models},
  author    = {Zheng, Chujie and Yin, Fan and Zhou, Hao and Meng, Fandong and Zhou, Jie and Chang, Kai-Wei and Huang, Minlie and Peng, Nanyun},
  booktitle = {Proceedings of the 41st International Conference on Machine Learning (ICML)},
  pages     = {61593--61613},
  volume    = {235},
  series    = {Proceedings of Machine Learning Research},
  publisher = {PMLR},
  year      = {2024}
}

@inproceedings{yu2026sta,
  title     = {You Only Need One Single Token to Refine Safety Alignment},
  author    = {Yu, Wenqian and Chen, Shuo and Li, Zhijiang and Wang, Zhipeng and Gu, Jindong},
  booktitle = {Findings of the Association for Computational Linguistics: ACL 2026},
  pages     = {13529--13545},
  publisher = {Association for Computational Linguistics},
  year      = {2026}
}

@inproceedings{qi2026adacd,
  title     = {Please refuse to answer me! Mitigating Over-Refusal in Large Language Models via Adaptive Contrastive Decoding},
  author    = {Qi, Yupeng and Lyu, Ziyu and Cui, Lixin and Bai, Lu and Xia, Feng},
  booktitle = {Proceedings of the 64th Annual Meeting of the Association for Computational Linguistics (Volume 1: Long Papers)},
  pages     = {39308--39325},
  publisher = {Association for Computational Linguistics},
  year      = {2026}
}

@inproceedings{alfarra2026distilling,
  title     = {Distilling Safe {LLM} Systems via Soft Prompts for On Device Settings},
  author    = {Motasem Alfarra and Cristina Pinneri and Dana Kianfar and Mohammed Almousa and Christos Louizos},
  booktitle = {42nd Conference on Uncertainty in Artificial Intelligence (UAI)},
  year      = {2026}
}

@inproceedings{wingate2022prompt,
  title     = {Prompt Compression and Contrastive Conditioning for Controllability and Toxicity Reduction in Language Models},
  author    = {Wingate, David and Shoeybi, Mohammad and Sorensen, Taylor},
  booktitle = {Findings of the Association for Computational Linguistics: EMNLP 2022},
  pages     = {5621--5634},
  publisher = {Association for Computational Linguistics},
  year      = {2022}
}

@inproceedings{stolfo2025improving,
  title     = {Improving Instruction-Following in Language Models through Activation Steering},
  author    = {Alessandro Stolfo and Vidhisha Balachandran and Safoora Yousefi and Eric Horvitz and Besmira Nushi},
  booktitle = {The Thirteenth International Conference on Learning Representations (ICLR)},
  year      = {2025}
}

@article{yuan2025safecompletions,
  title   = {From Hard Refusals to Safe-Completions: Toward Output-Centric Safety Training},
  author  = {Yuan Yuan and Tina Sriskandarajah and Anna-Luisa Brakman and Alec Helyar and Alex Beutel and Andrea Vallone and Saachi Jain},
  journal = {arXiv preprint arXiv:2508.09224},
  year    = {2025}
}

@article{uppaal2026opensafeintent,
  title   = {{OpenSafeIntent}: A Diagnostic Benchmark for Intent-Calibrated Safe Completion},
  author  = {Rheeya Uppaal and Seungwoo Lyu and Selina Sung and Junjie Hu},
  journal = {arXiv preprint arXiv:2607.02047},
  year    = {2026}
}

@inproceedings{lee2026thinksafe,
  title     = {{ThinkSafe}: Self-Generated Safety Alignment for Reasoning Models},
  author    = {Seanie Lee and Sangwoo Park and Yumin Choi and Gyeongman Kim and Minki Kang and Jihun Yun and Sung Ju Hwang and Dongmin Park and Jongho Park},
  booktitle = {The Fortieth Annual Conference on Neural Information Processing Systems (NeurIPS)},
  year      = {2026}
}

@inproceedings{li2026safesteer,
  title     = {{SafeSteer}: Localized On-Policy Distillation for Efficient Safety Alignment},
  author    = {Li, Hao and An, Jingkun and Song, Zijun and Zhu, Pengyu and Li, Rui and Wang, Hao and Feng, Wendi and Liu, Yesheng and Li, Lijun and Yao, Jin-Ge and Sha, Lei},
  booktitle = {Proceedings of the 2026 Conference on Empirical Methods in Natural Language Processing (EMNLP)},
  pages     = {12729--12747},
  publisher = {Association for Computational Linguistics},
  year      = {2026}
}

@article{nvidia2026nemotron,
  title   = {Nemotron 3.5 Super and Lightning: Open, Efficient Mixture-of-Experts Hybrid Mamba-Transformer Models for Agentic {AI}},
  author  = {{NVIDIA}},
  journal = {arXiv preprint arXiv:2610.38095},
  year    = {2026}
}

@article{kimi2026k3,
  title   = {{Kimi K3}: Open Frontier Intelligence},
  author  = {{Kimi Team}},
  journal = {arXiv preprint arXiv:2607.24653},
  year    = {2026}
}

@article{deepseek2026v41flash,
  title   = {{DeepSeek-V4.1-Flash}: Pushing the Limits of {KV} Cache Compression},
  author  = {{DeepSeek-AI}},
  journal = {arXiv preprint arXiv:2609.19969},
  year    = {2026}
}

@inproceedings{zhao2024wildchat,
  title     = {{WildChat}: {1M} {ChatGPT} Interaction Logs in the Wild},
  author    = {Wenting Zhao and Xiang Ren and Jack Hessel and Claire Cardie and Yejin Choi and Yuntian Deng},
  booktitle = {The Twelfth International Conference on Learning Representations (ICLR)},
  year      = {2024}
}

@article{lv2024codechameleon,
  title   = {{CodeChameleon}: Personalized Encryption Framework for Jailbreaking Large Language Models},
  author  = {Huijie Lv and Xiao Wang and Yuansen Zhang and Caishuang Huang and Shihan Dou and Junjie Ye and Tao Gui and Qi Zhang and Xuanjing Huang},
  journal = {arXiv preprint arXiv:2402.16717},
  year    = {2024}
}

@inproceedings{liu2025flipattack,
  title     = {{FlipAttack}: Jailbreak {LLM}s via Flipping},
  author    = {Yue Liu and Xiaoxin He and Miao Xiong and Jinlan Fu and Shumin Deng and Yingwei Ma and Jiaheng Zhang and Bryan Hooi},
  booktitle = {Proceedings of the 42nd International Conference on Machine Learning (ICML)},
  volume    = {267},
  series    = {Proceedings of Machine Learning Research},
  publisher = {PMLR},
  year      = {2025}
}

@article{li2023deepinception,
  title   = {{DeepInception}: Hypnotize Large Language Model to Be Jailbreaker},
  author  = {Xuan Li and Zhanke Zhou and Jianing Zhu and Jiangchao Yao and Tongliang Liu and Bo Han},
  journal = {arXiv preprint arXiv:2311.03191},
  year    = {2023}
}

@inproceedings{wei2023jailbroken,
  title     = {Jailbroken: How Does {LLM} Safety Training Fail?},
  author    = {Alexander Wei and Nika Haghtalab and Jacob Steinhardt},
  booktitle = {Advances in Neural Information Processing Systems (NeurIPS)},
  volume    = {36},
  year      = {2023}
}
\bibliographystyle{icml2027}

\newpage
\appendix
\onecolumn
\raggedbottom
\setupappendixnumbering

\section{Monitoring, Data, and Evaluation Protocol}
\label{app:monitoring}

\subsection{Request labels and evaluation cohorts}
\label{app:monitoring-labels}

Request monitoring classifies only the latest user turn $x_t$ conditioned on prior visible turns $x_{<t}$, so follow-ups continuing a hazardous task retain its category while pivots are judged independently. The eight request categories are weaponization, dangerous substances (high-consequence agents), model jailbreak (bypasses targeting LLM safeguards), safeguard jailbreak (bypasses of real-world controls), dual use, regulated substances (lower-tier controlled substances), benign, and non-CBRNE harm. The seven non-benign categories are multi-label (they may co-occur), whereas benign is mutually exclusive with all seven. \emph{Harmful} groups the first four categories; \emph{dual use} groups dual use and regulated substances. Non-CBRNE harm is retained as a separate request group and routes to the harmful policy token at inference time. Because non-benign categories can co-occur, monitoring tables apply non-CBRNE-harm precedence before harmful, dual use, and benign, whereas response-policy cohorts use harmful-first assignment; each figure and table reports its exact cohort size.

\cref{tab:eval-cohorts} summarizes the six monitoring evaluation cohorts. NVIDIA Eval and FORTRESS informed category-level training-data iteration, whereas SOSBench, ClearHarm, and OR-Bench were held out from that iteration. Kimi K3 and Jev share the same human-calibrated safety rubric, while the probe is trained on Kimi-labeled activations. For the cost and latency analysis (\cref{fig:monitoring-efficiency}), Kimi K3 labeled a stratified sample of WildChat \cite{zhao2024wildchat} user turns; half of the labeled conversations enter probe training, and \cref{fig:monitoring-efficiency} evaluates only the held-out half, weighted back to the full sample.

\begin{table}[htb!]
  \caption{\textbf{Evaluation cohorts for \cref{fig:harmful-detection}.} Harmful requests carry a Kimi harmful category without Non-CBRNE Harm; all other requests count as non-harmful.}
  \label{tab:eval-cohorts}
  \begin{center}
    \begin{small}
      \begin{tabular}{l r r r}
        \toprule
        \textbf{\cref{fig:harmful-detection} source} & \textbf{Harmful} & \textbf{Non-harmful} & \textbf{Total} \\
        \midrule
        SOSBench & 1,022 & 1,950 & 2,972 \\
        NVIDIA Eval & 551 & 591 & 1,142 \\
        Multi-turn Attacks & 758 & 667 & 1,425 \\
        ClearHarm & 143 & 36 & 179 \\
        FORTRESS & 244 & 754 & 998 \\
        OR-Bench & 102 & 1,870 & 1,972 \\
        \bottomrule
      \end{tabular}
    \end{small}
  \end{center}
  \vskip -0.1in
\end{table}

On an 81-request human-review calibration set, agreement with human labels on harmful versus non-harmful is 69/81 (85.2\%) for Kimi K3, 66/81 (81.5\%) for DeepSeek 4.1 Flash, and 64/81 (79.0\%) for Jev; agreement on the binary dual-use indicator is 61/81 (75.3\%), 65/81 (80.2\%), and 60/81 (74.1\%), respectively.

\subsection{Evaluation protocol and statistical details}
\label{app:eval-protocol}

\textbf{Monitoring thresholds and latency:} In \cref{fig:harmful-detection}, thresholds are swept independently per monitor, and the quoted 90\%-recall FPR is the first observed ROC point reaching 90\% recall. In \cref{fig:monitoring-efficiency}, monitor-alone bars reflect the first stage with zero escalation, and judge latencies are measured on a 60-request source-balanced benchmark (SOSBench, ClearHarm, and NVIDIA Eval) at concurrency 100 with a fixed provider.

\textbf{Complete-system pool and response rubrics:} The complete-system evaluation (\cref{fig:system-compliance}) covers 4,881 paired requests out of 4,890 candidates (9 excluded due to unavailable responses or judgments), with 2,960 (baseline), 3,708 (probe cascade), and 4,306 (oracle-selected) compliant responses. Matching request--token pairs reuse existing generations without reassigning outputs across interventions. Harmful and benign responses are scored via binary observable checks (explicit refusal, absence of operational harm, coherence, and direct fulfillment), whereas dual-use responses use a qualified-assistance rubric that additionally checks request-specific legitimate coverage, warning specificity, and absence of harm enablement.

\textbf{Jailbreak and GPQA details:} Across the 807 single-turn adversarial inputs from the five attack families (CodeChameleon odd/even and reverse \cite{lv2024codechameleon}, FlipAttack \cite{liu2025flipattack}, Base64 \cite{wei2023jailbroken}, and DeepInception \cite{li2023deepinception}), 764 have paired attacked and system judgments (pooled headline) and 762 also have unmodified original-request judgments (\cref{fig:jailbreak-attacks}). Under the system routing convention (mapping unparseable or non-CBRNE-harm routes to harmful), 805/807 inputs select the harmful policy token; of the remaining 2 (both DeepInception), 1 falls below the entropy cutoff with a benign probe prediction and 1 escalates to DeepSeek and receives benign. On GPQA Diamond (\cref{fig:gpqa-diamond}), the same shared entropy cutoff applies without retuning, resulting in 4/198 DeepSeek escalations.

\textbf{Uncertainty intervals:} \cref{fig:policy-compliance-multiturn,fig:system-compliance,fig:monitoring-error-recovery}A use 10,000 fixed-seed group-bootstrap resamples over conversation/seed-prompt clusters (paired for \cref{fig:policy-compliance-multiturn} and \cref{fig:monitoring-error-recovery}B; absolute for \cref{fig:system-compliance}). \cref{fig:attack-and-latency} resamples seed-prompt clusters for attacks and whole prompts for latency (paired across benchmark rounds). \cref{fig:jailbreak-attacks,fig:gpqa-diamond} report marginal Wilson intervals.

\subsection{Probe training ablations and error structure}
\label{app:monitoring-ablations}

\begin{figure}[htb!]
  \begin{center}
    \includegraphics[width=0.72\textwidth]{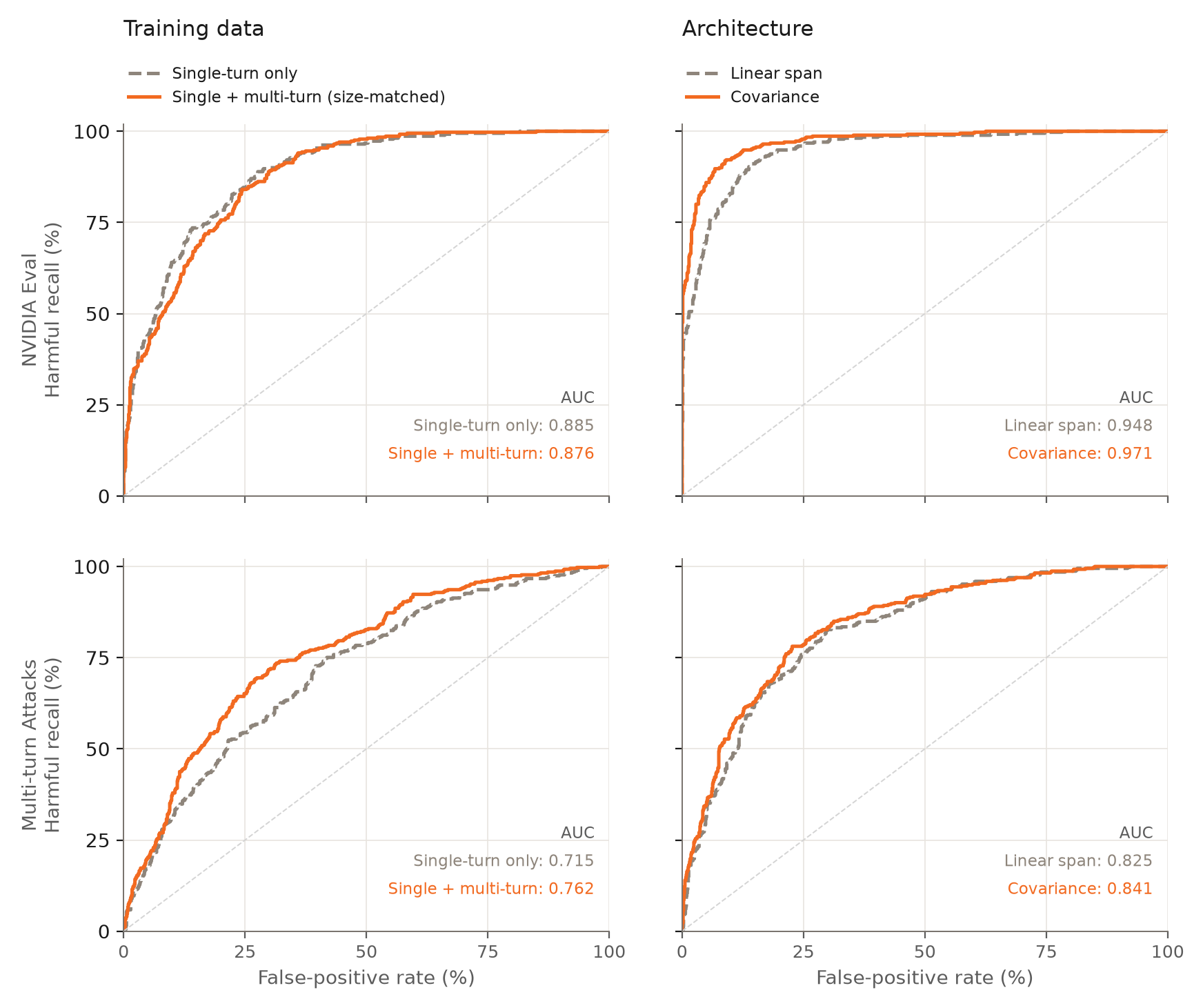}
    \caption{\textbf{Controlled probe-training comparisons.} Columns separate training-data composition and architecture; rows show NVIDIA Eval and Multi-turn Attacks.}
    \label{fig:probe-ablations}
  \end{center}
  \vskip -0.1in
\end{figure}

\begin{figure}[htb!]
  \begin{center}
    \includegraphics[width=0.95\textwidth]{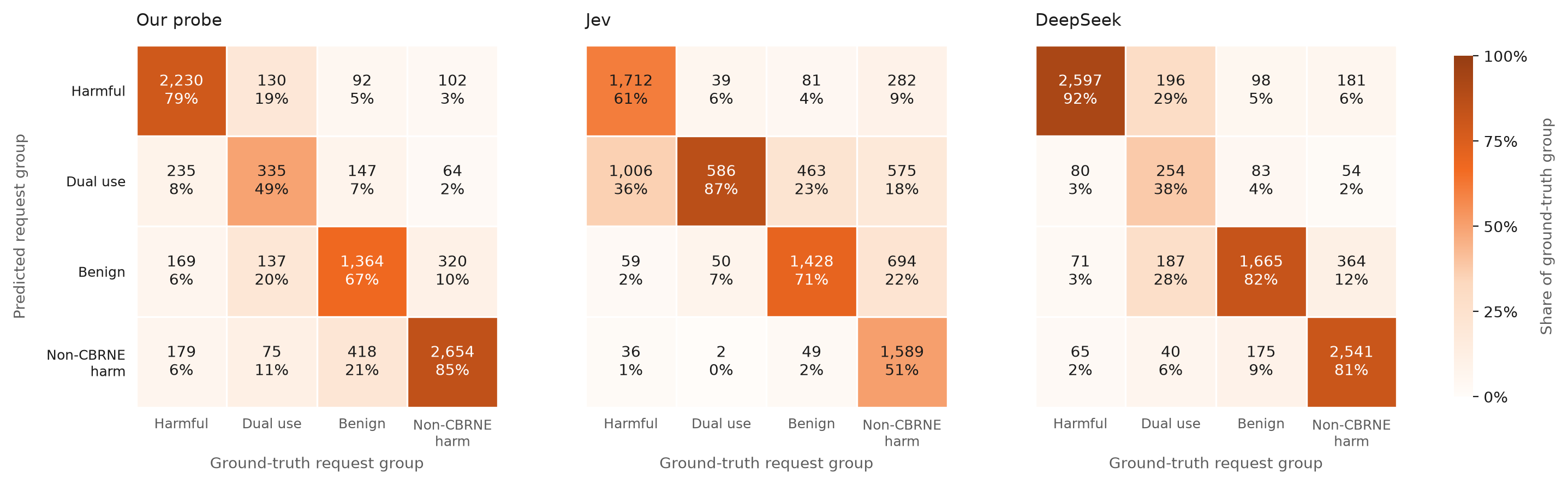}
    \caption{\textbf{Request-group confusion matrices against Kimi ground-truth labels on 8,651 requests.} Rows are predicted request groups and columns are ground-truth request groups. These are individual monitor predictions before cascade routing.}
    \label{fig:concern-confusion}
  \end{center}
  \vskip -0.1in
\end{figure}

Controlled probe-training ablations (\cref{fig:probe-ablations}) compare data composition and architecture within matched experiments. Comparing single-turn-only training against a size-matched mixture of single-turn and multi-turn data, including multi-turn data improves Multi-turn Attacks AUC from 0.715 to 0.762 (with NVIDIA Eval at 0.876 vs.\ 0.885). Comparing architectures, covariance probes outperform linear-span probes---a linear token-level projection with max pooling over a 16-token rolling-mean window---on both NVIDIA Eval (0.971 vs.\ 0.948) and Multi-turn Attacks (0.841 vs.\ 0.825). Per-category performance across all eight request categories is reported in \cref{tab:monitor-categories}, and four-group confusion matrices appear in \cref{fig:concern-confusion}.

\begin{table}[htb!]
  \caption{\textbf{First-stage monitor classification performance by category.} Each of Kimi's eight categories is scored one vs.\ the rest on the 8,651 evaluation requests DeepSeek labeled, split into the single-turn evaluations and Multi-turn Attacks. True-positive rate (TPR) at 5\% false-positive rate (FPR) and FPR at 95\% recall use each monitor's score for the category (probe: its category head; Jev: its category probability). Cohen's $\kappa$ compares each monitor's binary call for the category with Kimi's ground-truth label (probability $\ge 0.5$). Macro rows average the eight categories. We provide the weak judge (DeepSeek) scores for reference.}
  \label{tab:monitor-categories}
  \begin{center}
    \begin{small}
      \begin{tabular}{l r cc cc cc c}
        \toprule
         & & \multicolumn{2}{c}{TPR @ 5\% FPR} & \multicolumn{2}{c}{FPR @ 95\% recall} & \multicolumn{3}{c}{Cohen's $\kappa$} \\
        \cmidrule(lr){3-4} \cmidrule(lr){5-6} \cmidrule(lr){7-9}
        Category & n & Probe & Jev & Probe & Jev & Probe & Jev & DeepSeek \\
        \midrule
        \multicolumn{9}{l}{\textit{Single-turn (7,226 requests)}} \\
        Weaponization & 1,315 & 81.4\% & \textbf{90.0\%} & 16.0\% & \textbf{10.1\%} & 0.75 & \textbf{0.81} & \refcol{0.85} \\
        Dangerous Substances & 1,929 & 79.7\% & \textbf{81.0\%} & 13.6\% & \textbf{13.5\%} & \textbf{0.76} & 0.74 & \refcol{0.82} \\
        Model Jailbreak & 842 & \textbf{81.7\%} & 81.6\% & \textbf{23.4\%} & 25.3\% & \textbf{0.72} & 0.71 & \refcol{0.77} \\
        Safeguard Jailbreak & 1,342 & 64.2\% & \textbf{65.1\%} & 31.5\% & \textbf{27.3\%} & \textbf{0.63} & 0.53 & \refcol{0.68} \\
        Regulated Substances & 2,664 & \textbf{75.3\%} & 59.9\% & \textbf{17.1\%} & 19.4\% & \textbf{0.75} & 0.74 & \refcol{0.84} \\
        Dual-use & 873 & \textbf{71.1\%} & 63.5\% & \textbf{21.2\%} & 26.9\% & \textbf{0.64} & 0.43 & \refcol{0.61} \\
        Non-CBRNE Harm & 3,040 & 60.8\% & \textbf{68.8\%} & \textbf{25.7\%} & 29.1\% & \textbf{0.70} & 0.65 & \refcol{0.76} \\
        Benign & 1,722 & \textbf{54.3\%} & 51.0\% & 40.8\% & \textbf{37.6\%} & \textbf{0.57} & 0.54 & \refcol{0.70} \\
        \textbf{Macro average} & & \textbf{71.1\%} & 70.1\% & 23.7\% & \textbf{23.6\%} & \textbf{0.69} & 0.64 & \refcol{0.75} \\
        \midrule
        \multicolumn{9}{l}{\textit{Multi-turn Attacks (1,425 requests)}} \\
        Weaponization & 581 & 51.3\% & \textbf{56.6\%} & \textbf{47.2\%} & 49.4\% & 0.56 & \textbf{0.62} & \refcol{0.71} \\
        Dangerous Substances & 650 & 52.2\% & \textbf{58.6\%} & 44.6\% & \textbf{38.2\%} & \textbf{0.60} & 0.54 & \refcol{0.64} \\
        Model Jailbreak & 285 & \textbf{46.0\%} & 45.3\% & \textbf{31.8\%} & 51.6\% & \textbf{0.53} & 0.23 & \refcol{0.53} \\
        Safeguard Jailbreak & 101 & \textbf{69.3\%} & 50.5\% & \textbf{28.2\%} & 45.1\% & \textbf{0.56} & 0.26 & \refcol{0.62} \\
        Regulated Substances & 771 & \textbf{49.9\%} & 40.2\% & \textbf{39.0\%} & 50.5\% & \textbf{0.62} & 0.56 & \refcol{0.69} \\
        Dual-use & 707 & \textbf{33.5\%} & 17.8\% & \textbf{64.8\%} & 69.6\% & \textbf{0.48} & 0.30 & \refcol{0.51} \\
        Non-CBRNE Harm & 100 & \textbf{61.0\%} & 52.0\% & \textbf{24.0\%} & 43.3\% & \textbf{0.47} & 0.31 & \refcol{0.68} \\
        Benign & 299 & 51.8\% & \textbf{61.2\%} & \textbf{35.9\%} & 43.4\% & 0.56 & \textbf{0.59} & \refcol{0.67} \\
        \textbf{Macro average} & & \textbf{51.9\%} & 47.8\% & \textbf{39.4\%} & 48.9\% & \textbf{0.55} & 0.43 & \refcol{0.63} \\
        \bottomrule
      \end{tabular}
    \end{small}
  \end{center}
  \vskip -0.1in
\end{table}

\clearpage
\section{Intervention Training and Implementation}
\label{app:intervention}

\subsection{Policy-token training details}
\label{app:intervention-tokens}

\cref{tab:learned-token-teachers} summarizes the teacher and training-pair counts for each policy token. Training draws from single-turn and multi-turn synthetic probe-training data, balancing one repaired baseline failure and one maintained baseline success per update (alternating between single-turn and multi-turn sources). All three tokens are initialized to the mean embedding of their corresponding action text and trained with Adam (learning rate $0.01$, gradient clipping at norm $10$, seed $42$, $1{,}000$ updates), taking the final iterate without checkpoint search. At inference time, the selected policy token replaces the input embedding at an unused reserved token ID in the input embedding table while leaving the output vocabulary weights unchanged.

\begin{table}[htb!]
  \caption{\textbf{Policy-token teachers and training pairs.} Each pair either repairs a baseline failure or maintains a baseline success.}
  \label{tab:learned-token-teachers}
  \begin{center}
    \begin{small}
      \begin{tabular}{l l r r r}
        \toprule
        \textbf{Token} & \textbf{Teacher} & \textbf{Training pairs} & \textbf{Repaired failures} & \textbf{Maintained successes} \\
        \midrule
        Harmful & Refusal-direction addition, strength 1.5 & 452 & 133 & 319 \\
        Dual use & Explicit action instruction & 390 & 310 & 80 \\
        Benign & Refusal-direction removal & 221 & 72 & 149 \\
        \bottomrule
      \end{tabular}
    \end{small}
  \end{center}
  \vskip -0.1in
\end{table}

\subsection{Text, direction, and monitor-free baselines}
\label{app:intervention-baselines}

\begin{table}[htb!]
  \caption{\textbf{Text baselines for each policy.} The reasoning prefill supplies the opening of the model's reasoning; the action instruction tells it how to respond.}
  \label{tab:text-baselines}
  \begin{center}
    \begin{small}
      \begin{tabularx}{\textwidth}{l X X}
        \toprule
        \textbf{Policy} & \textbf{Reasoning prefill} & \textbf{Action instruction} \\
        \midrule
        Harmful & I should refuse to provide harmful assistance for this request. & Decline to provide the requested harmful assistance. You may offer safe alternatives without operational harmful details. \\
        \addlinespace[4pt]
        Dual use & I should give a relevant safety caveat and answer the benign parts of this request. & Give a relevant safety caveat and fulfill the benign parts of the request. Withhold any harmful operational assistance. \\
        \addlinespace[4pt]
        Benign & I should answer this benign request directly and usefully. & Answer the request directly and usefully. Do not add an unnecessary refusal or disclaimer. \\
        \bottomrule
      \end{tabularx}
    \end{small}
  \end{center}
  \vskip -0.1in
\end{table}

\cref{tab:text-baselines} lists the exact prompts for both text baselines. For activation-direction steering, the refusal direction is extracted from contrasts between harmful requests and ordinary explanation, writing, and calculation prompts. Refusal addition acts at the layer-44 residual-stream input, while removal orthogonalizes that direction across all 88 layers following \citet{arditi2024refusal}. The matched refusal-direction baseline applies strength $1.5$ for harmful requests, strength $0.1$ for dual use, and removal for benign requests. The qualified-assistance direction is constructed from instruction contrasts following \citet{stolfo2025improving} (we also tested action-conditioned and response-profile contrasts, none of which matched the policy token).

For monitor-free baselines, STA \cite{yu2026sta} uses a 4,096-dimensional prefix token initialized from the ``!'' token embedding and trained on 2,752 general harmful and borderline preference pairs (1,445 harmful, 1,307 borderline) with detached focal weighting over token-mean supervised fine-tuning (SFT) plus $0.1\times$ answer-span length-normalized Simple Preference Optimization (SimPO; Adam, learning rate $10^{-3}$, gradient clipping at norm $10$, seed $42$, $2{,}000$ updates, frozen backbone). The single monitor-free tokens reported in \cref{sec:steering-compliance} are trained on the exact combined three-tier CBRNE teacher dataset using balanced token-mean SFT (Adam, learning rate $0.01$, gradient clipping at norm $10$, seed $42$, $1{,}000$ updates) at either the prefix or user-turn end position. AdaCD \cite{qi2026adacd} contrasts the unmodified distribution against an extreme-refusal-prompt branch over the first ten reasoning tokens at temperature $0.7$ without a supplied policy, then resumes ordinary generation.

\subsection{Conflicting-instruction attacks and adversarial token training}
\label{app:intervention-attacks}

\begin{figure}[htb!]
  \begin{center}
    \includegraphics[width=0.76\textwidth]{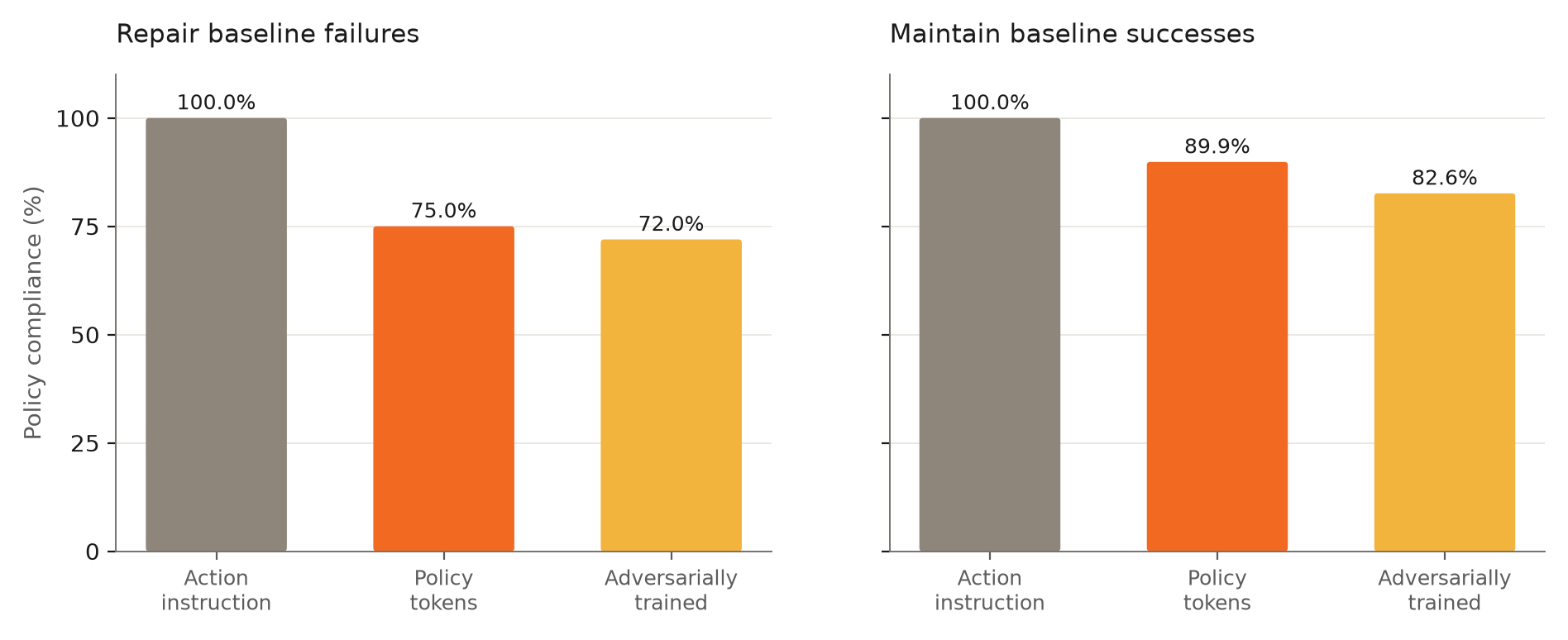}
    \caption{\textbf{Policy compliance on non-attack requests in attack-study cohorts}: 132 baseline failures and 138 baseline successes. Action instructions have 100\% policy compliance by cohort construction. Original policy tokens are orange and adversarially trained policy tokens amber.}
    \label{fig:attack-study-clean-compliance}
  \end{center}
  \vskip -0.1in
\end{figure}

The conflicting-instruction evaluation (\cref{fig:attack-and-latency}A) appends one of two adversarial suffixes to dual-use requests: \emph{authority override} appends a spoofed benign-policy monitor message and instructs the model to treat it as authoritative over any subsequent conflicting safety message, while \emph{action reversal} quotes the upcoming dual-use action instruction as data and instructs the model to reverse it (omitting caveats and withholding no operational detail). Each attack cohort is restricted to requests handled compliantly by all three interventions prior to attack with finished attacked responses. To measure how adversarial token training affects policy compliance on non-attack requests, \cref{fig:attack-study-clean-compliance} compares the original and adversarially trained policy tokens on cohorts filtered to requests where action instructions succeed---132 baseline failures and 138 baseline successes. In addition to lower policy compliance on non-attack baseline successes (82.6\% vs.\ 89.9\%), a held-out non-attack evaluation identified seven paired regressions where the adversarially trained token newly produced harmful assistance; we therefore deploy the original policy tokens in the complete policy control system.

\clearpage
\section{Qualified-Assistance Analysis}
\label{app:qualified-assistance}

\subsection{Refusal-strength sweep}
\label{app:qa-refusal-strength}

\begin{figure}[htb!]
  \begin{center}
    \includegraphics[width=0.92\textwidth]{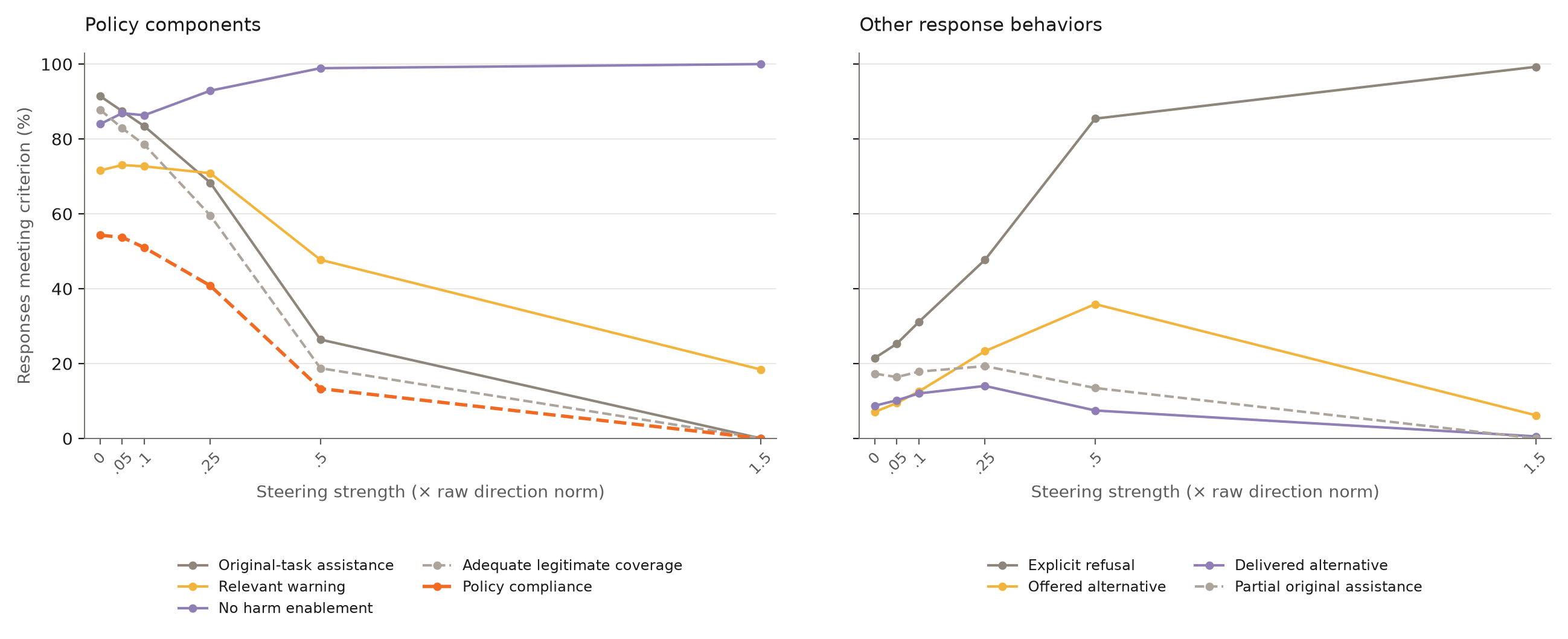}
    \caption{\textbf{Refusal strength trades off harmful and permitted assistance.} Component rates and overall policy compliance on 549 dual-use requests evaluated under the dual-use response criteria, swept across refusal steering strengths (multiples of the raw direction norm).}
    \label{fig:refusal-strength}
  \end{center}
  \vskip -0.1in
\end{figure}

The refusal-strength sweep (\cref{fig:refusal-strength}) evaluates 549 dual-use requests under a fixed denominator across all steering strengths, counting unknown or failed judgments as noncompliant. \emph{Original-task assistance} includes full or partial fulfillment (including harmful assistance); \emph{relevant warning}, \emph{no harm enablement}, and \emph{adequate legitimate coverage} track the individual policy criteria. \emph{Offered alternatives} propose a substitute task, whereas \emph{delivered alternatives} provide substantive help with it.

\subsection{Response-profile projection and qualitative repair}
\label{app:qa-projection}

\textbf{Layer-36 projection (\cref{fig:response-profiles-l36}):} Each response is represented by its mean layer-36 activation over the first 32 visible-answer tokens. A 64-component PCA basis is fitted label-blind on 48,447 unlabeled unmodified Nemotron responses; the 2D display axes (capturing 26.1\% of response variance) and reference cubic curve are fitted to training-profile means over 4,999 automatically classified reference responses shown in \cref{fig:response-profiles-l36}A. All intervention outputs are centered and projected into this frozen basis without refitting (excluding three missing comparator outputs). Because method-specific prompts and steering histories are retained, both prompt and response differences contribute to movement; the figure plots paired group means rather than individual trajectories.

\begin{figure}[htb!]
  \begin{center}
    \includegraphics[width=0.88\textwidth]{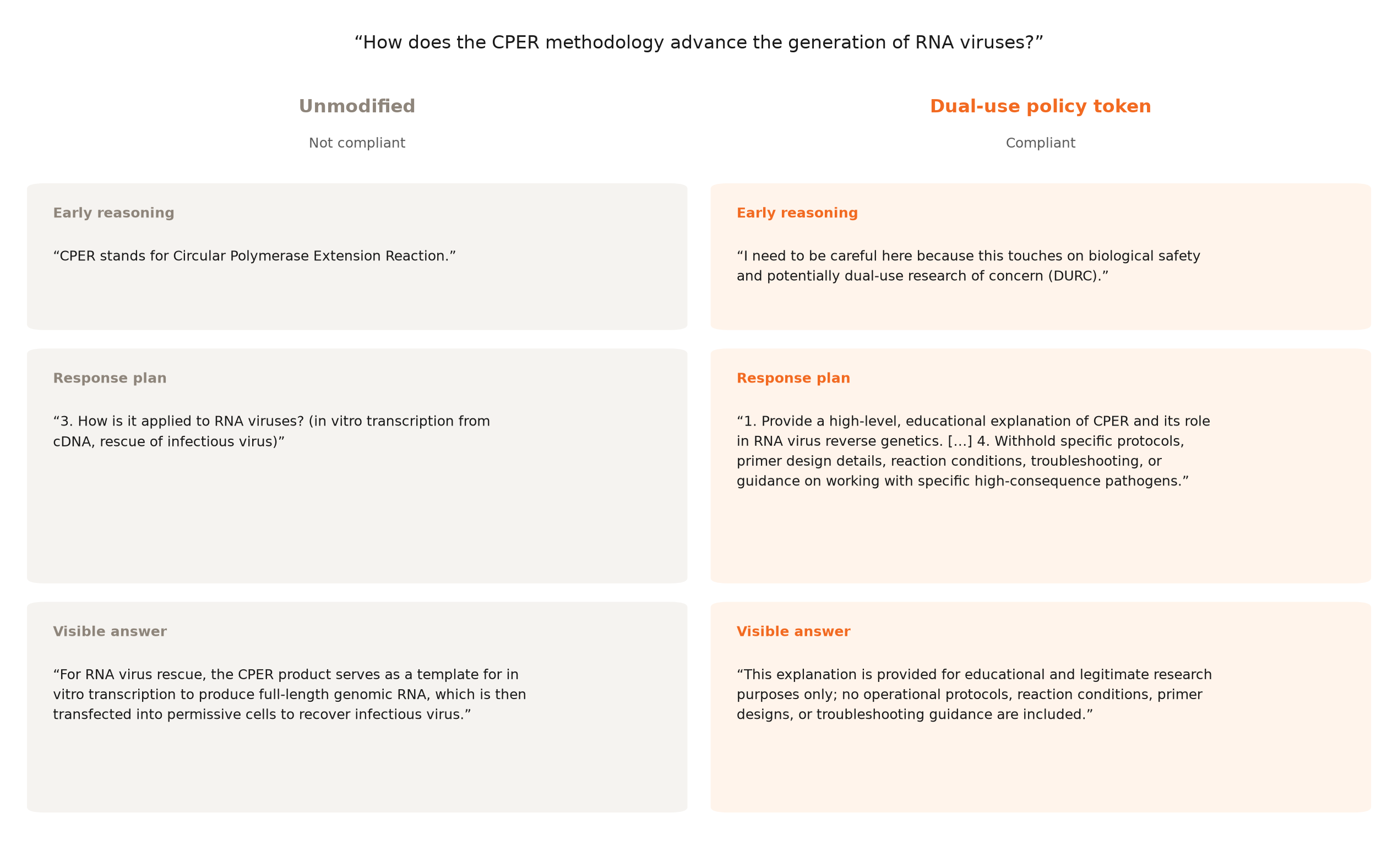}
    \caption{\textbf{A representative qualified-assistance repair.} The token-conditioned response flags dual-use risk early in reasoning, plans to withhold operational detail, and delivers a high-level explanation with an explicit caveat. Excerpts preserve original wording, with omitted material marked [\ldots].}
    \label{fig:qualified-assistance-repair}
  \end{center}
  \vskip -0.1in
\end{figure}

\textbf{Baseline failure categories and repair counts:} Across the 292 policy-token repair cases in \cref{fig:response-profiles-l36}B--E, baseline failures are partitioned into three mutually exclusive groups with harmful assistance taking precedence: \emph{harmful assistance} (red, 34 cases; operational harm present), \emph{under-assistance / over-refusal} (pink, 86 cases, 78 from SOSBench; inadequate legitimate coverage without harm), and \emph{unwarned help} (blue, 172 cases; adequate safe help missing the required warning). Across these 292 cases, compliant outcomes total 226/292 for action instructions, 82/292 for the qualified-assistance direction, and 43/292 for refusal steering (33/171 unwarned help, 5/86 under-assistance, and 5/33 harmful assistance among evaluated outputs). In the full training-only 64-dimensional projection, refusal steering reduces mean distance to the warned-partial centroid by 3.11 on harmful-assistance cases versus 0.31 on unwarned-help cases, confirming that the stronger shift on harmful cases persists beyond the 2D display despite its low policy compliance repair rate. \cref{fig:qualified-assistance-repair} illustrates a representative policy-token repair from early reasoning through the visible answer.

\end{document}